\documentclass{ieeetj}
\usepackage[table,xcdraw]{xcolor}
\usepackage{cite}
\usepackage{amsmath,amssymb,amsfonts}
\usepackage{graphicx}
\usepackage{textcomp}
\usepackage{url}
\usepackage{booktabs}
\usepackage{multirow}
\usepackage{makecell}
\let\labelindent\relax
\usepackage{enumitem}
\usepackage{ulem}
\usepackage{hyperref}
\usepackage{orcidlink}
\providecommand{\orcidicon}[1]{\orcidlink{#1}}
\hypersetup{hidelinks=true,hypertexnames=false}
\usepackage[ruled,vlined]{algorithm2e}

\newcommand{\settablefont}{\fontsize{6.8}{14.8}\selectfont}

\newcommand{\egi}{\textit{e.g.}}
\newcommand{{\etal}}{\textit{et al.}}
\newcommand\clb[1]{{\color{black}{#1}}}
\AtBeginDocument{\definecolor{tmlcncolor}{cmyk}{0.93,0.59,0.15,0.02}\definecolor{NavyBlue}{RGB}{0,86,125}}

\def\OJlogo{}
\def\seclogo{}

\makeatletter
\let\TFRoriginalheadings\ps@headings
\def\ps@headings{%
    \TFRoriginalheadings
    \def\@oddfoot{\hbox to \textwidth{\hfil{\rffont\thepage}}}%
    \def\@evenfoot{\hbox to \textwidth{{\rffont\thepage}\hfil}}%
}
\let\TFRoriginalplain\ps@plain
\def\ps@plain{%
    \TFRoriginalplain
    \def\@oddfoot{\hbox to \textwidth{\hfil{\rffont\thepage}}}%
    \def\@evenfoot{\hbox to \textwidth{{\rffont\thepage}\hfil}}%
}
\makeatother

\begin{document}
\pagestyle{headings}

\markboth{AppiaDet: A Deployable Drivable Area Detection Network}{Ma et al.}

\title{AppiaDet: A Deployable\\
Drivable Area Detection Network\\
with Interpretable Geometric Feature\\
Transformation and Infusion}

\author{YU MA\,\orcidicon{0009-0000-8536-5444}\affilmark{1}}
\author{YI FENG\,\orcidicon{0009-0005-4885-0850}\affilmark{1}}
\author{ZUYI XIONG\,\orcidicon{0009-0001-2764-9112}\affilmark{1}}
\author{ZHONGXING YANG\,\orcidicon{0009-0006-1415-5216}\affilmark{1}}
\author{MINGJIAN SUN\,\orcidicon{0000-0001-8719-524X}\affilmark{2}}
\author{FEIFEI ZHANG\,\orcidicon{0009-0000-7393-0581}\affilmark{3}}
\author{RUI FAN\,\orcidicon{0000-0003-2593-6596}\affilmark{1,4,5,6,7,8}
(Senior Member, IEEE)}

\affil{College of Electronic and Information Engineering,
Tongji University, Shanghai 201804, China}

\affil{Department of Control Science and Engineering,
Harbin Institute of Technology,
Harbin, Heilongjiang 150001, China}

\affil{NIO Inc., Shanghai 201804, China}

\affil{Shanghai Research Institute for Intelligent Autonomous Systems,
Tongji University, Shanghai 201804, China}

\affil{Shanghai Institute of Intelligent Science and Technology,
Tongji University, Shanghai 201804, China}

\affil{Shanghai Key Laboratory of Intelligent Autonomous Systems,
Tongji University, Shanghai 201804, China}

\affil{State Key Laboratory of Autonomous Intelligent Unmanned Systems,
Tongji University, Shanghai 201804, China}

\affil{Frontiers Science Center for Intelligent Autonomous Systems
(Ministry of Education),
Tongji University, Shanghai 201804, China}

\corresp{CORRESPONDING AUTHOR: RUI FAN (rui.fan@ieee.org).}

\authornote{This work was supported in part by the National Natural Science Foundation of China under Grant 62473288, and Grant 62233013, in part by the Explorers Program of Shanghai (Basic Research Funding) under Grant 26TS1404200, in part by the Fok Ying Tung Education Foundation under Grant 2026094, in part by the Fundamental Research Funds for the Central Universities, in part by NIO University Programme (NIO UP), and in part by the Xiaomi Young Talents Program.}

\begin{abstract}
LiDARs and stereo cameras are commonly used in drivable area detection to acquire 3D spatial information. However, multi-source data fusion methods rely heavily on high-precision hardware synchronization, calibration, and rectification, which complicates practical deployment. Furthermore, most existing approaches are evaluated on public driving datasets and often yield only marginal accuracy gains. They often overlook the balance between accuracy and efficiency, a factor that is particularly vital for real-world applications. To address these challenges, in this study, we propose AppiaDet, a novel single-source drivable area detection network, which is robust, highly efficient, and deployable. Specifically, we incorporate a lightweight branch for unsupervised monocular depth estimation, followed by an interpretable geometric feature transformation and infusion process to implicitly capture planar characteristics. Moreover, we create a new drivable area detection dataset, referred to as Appia-DAD, collected with a wheeled bipedal robot under diverse and challenging environmental conditions. Extensive experiments \clb{on KITTI, Appia-DAD, nuScenes, ORFD, and Agricultural Off-Road, together with zero-shot evaluation on Cityscapes, demonstrate the superiority of AppiaDet for drivable area detection and multi-class semantic segmentation.
Comparisons with state-of-the-art methods and object-goal navigation experiments further demonstrate its computational efficiency and practical applicability.}
The source code is available at \url{https://mias.group/AppiaDet}.
\end{abstract}


\maketitle
\normalem

\section{Introduction}
\label{sect.intro}

\subsection{Background}
\label{sect.background}
\IEEEPARstart{A}{fter} a long and demanding day,  the prospect of relaxing in a self-driving car that takes over all driving responsibilities is both compelling and increasingly realistic \cite{mav_sr, TSMCS3}. Similarly, the vision of dependable mobile robots autonomously handling routine domestic tasks continues to attract significant interest, reflecting broader aspirations for intelligent, assistive technologies in daily life \cite{nav_object_sr, tcyb_wanghengli}. Realizing these aspirations hinges on enabling reliable, obstacle-free navigation in intelligent ground vehicles, with drivable area detection serving as a core component \cite{leg_wheeled, TFR1, TFR2}.

\begin{figure}[t!]
	\centering
	\includegraphics[width=0.49 \textwidth]{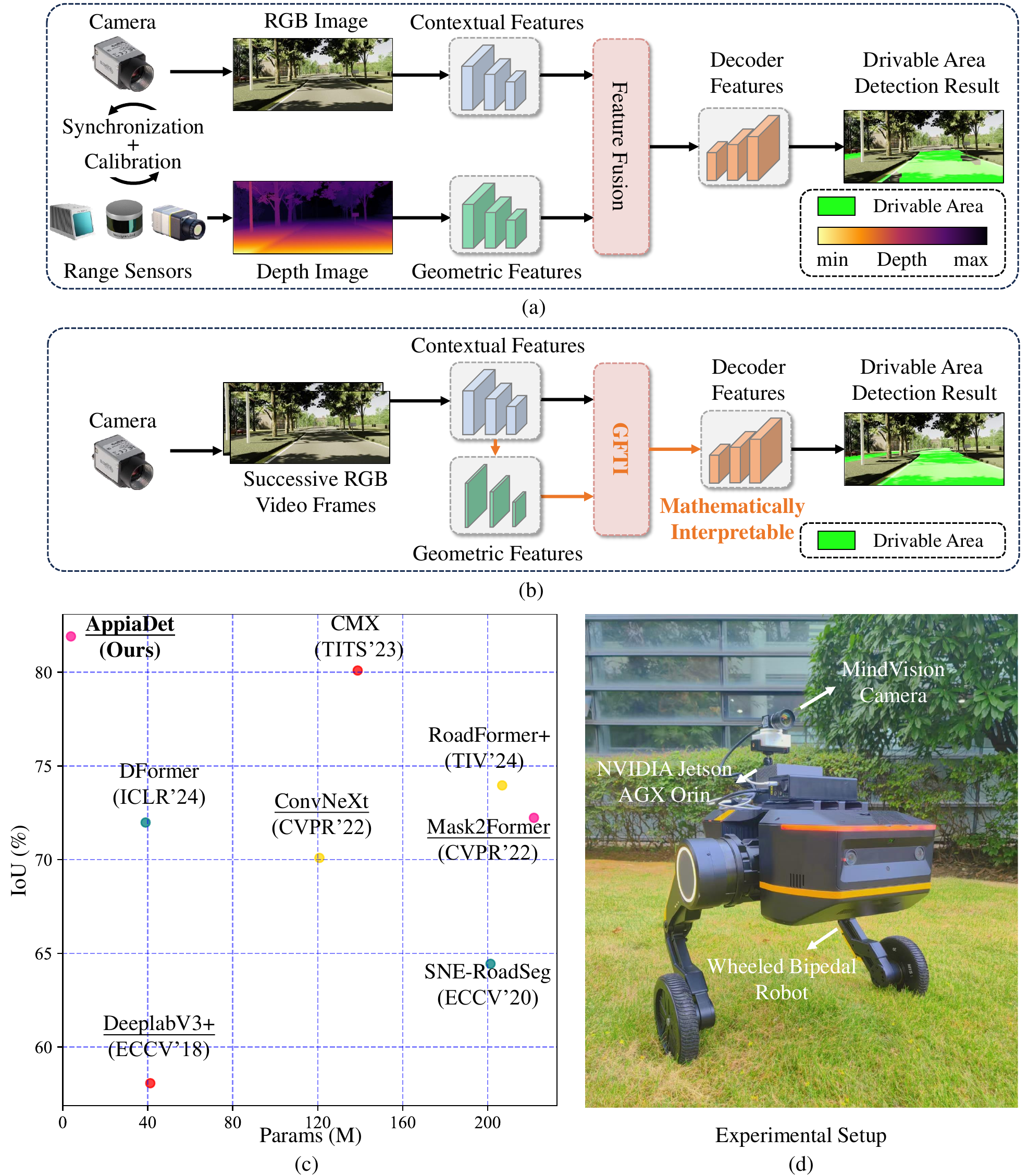}
	\caption{
    (a) The existing framework of multi-source drivable area detection networks; (b) The framework of AppiaDet. (c) Intersection over union (IoU) versus learnable parameters (Params) among state-of-the-art (SoTA) drivable area detection networks, where single-source methods are shown with underlines. AppiaDet achieves superior performance in both accuracy and efficiency; (d) Our experimental setup.}
    
\label{fig.cover_fig}
\end{figure}

Single-source drivable area detection networks that rely solely on RGB images are often vulnerable to challenging illumination and weather conditions \cite{wang2025segnet4d, hazirbas2017fusenet, shi2024fast, TSMCS2}. To tackle this issue, recent studies \cite{luo2025bevplace, min2022orfd, chen2024joint, feng2025sne_roadsegv2} have focused on incorporating additional data sources through the fusion of heterogeneous features extracted using two independent encoders with separate learnable parameters, as shown in Fig. \ref{fig.cover_fig}(a). Compared to unstructured sparse LiDAR point clouds, structured dense depth maps generated via monocular depth estimation or binocular stereo matching share the same resolution as RGB images. This eliminates the need for complicated post-processing operations, such as point cloud accumulation and projection, and makes heterogeneous feature fusion more practical for real-world applications~\cite{3dff}. In addition, depth acquisition using a single movable camera omits the need for high-precision hardware synchronization and extrinsic calibration typically required in multi-sensor systems. On the other hand, surface normals, typically derived through depth-to-normal transformation \cite{cp2tv}, represent local planar characteristics and have demonstrated greater effectiveness in drivable area detection than raw depth or disparity data \cite{fan2020sne}. Nevertheless, recent studies generally overlook the trade-off between accuracy and efficiency \cite{zhang2023cmx, min2022orfd, huang2024roadformer+}, placing disproportionate emphasis on marginal accuracy gains over public benchmarks that lack sufficient complexity and variability \cite{li2023roadformer}. To address the aforementioned limitations, this study boosts the efficiency of drivable area detection without compromising accuracy. The proposed method is comprehensively evaluated on multiple real-world datasets, demonstrating superior robustness under diverse and challenging environmental conditions.

\subsection{Existing Challenges and Motivation}
\label{sect.challenges_motivation}

As illustrated in Fig. \ref{fig.cover_fig}(a), existing multi-source drivable area detection networks typically extract contextual features from RGB images and geometric features from 3D spatial cues \cite{zhang2023cmx, ha2017mfnet, sun2019rtfnet, min2022orfd}. These heterogeneous features are subsequently fused and fed into the decoder for per-pixel classification. Compared to the computationally intensive encoders used for informative feature extraction, the decoders in these networks are often more lightweight \cite{cheng2021maskfomer, xie2021segformer}. As reported in previous studies \cite{godard2019digging, huang2020unet}, features in the encoder and decoder are highly correlated due to their shared hierarchical structure and the progressive nature of feature transformation across network stages. Nevertheless, omitting the heavyweight encoder for geometric feature extraction while leveraging features from a lightweight decoder for fusion remains a largely unexplored research direction that warrants further investigation.

Moreover, while surface normals contain informative planar characteristics and have shown greater applicability to drivable area detection than depth, existing studies \cite{min2022orfd, zhang2023cmx} primarily derive surface normal from depth obtained using an additional sensor and feed them into a computationally intensive encoder for geometric feature extraction, as depicted in Fig. \ref{fig.cover_fig}(a). Given that only the geometric features extracted from surface normals are ultimately utilized, a promising yet underexplored alternative is to directly transform the decoder features learned through an auxiliary monocular depth estimation task into \clb{surface normal features, without explicitly generating and re-encoding surface normal maps.}
Introducing such an auxiliary task eliminates the requirements for additional sensors, and the resulting computational overhead is negligible, especially when the task leverages the same encoder used for drivable area detection and employs a separate yet highly lightweight decoder, as depicted in Fig. \ref{fig.cover_fig}(b).

In addition, existing studies \cite{huang2024roadformer+, hazirbas2017fusenet} predominantly focus on driving scenarios and evaluating algorithm performance on public datasets that are relatively unchallenging. Nonetheless, as discussed above, drivable area detection is also a key ingredient of the perception system in mobile robots, which generally operate in unstructured, cluttered indoor environments with lighting variations and reflective interference \cite{zhang2023cmx}. Thus, collecting new data across diverse scenarios using mobile robots and comprehensively evaluating algorithm performance should also be prioritized.

\subsection{Novel Contributions}
\label{sect.contributions}

To overcome the above-mentioned limitations, this study presents a novel single-source network, known as \textit{AppiaDet}, which enables robust, real-time, and deployable drivable area detection by leveraging an interpretable geometric feature transformation and infusion (GFTI) strategy. Rather than leveraging additional range sensors, \egi, LiDARs and stereo cameras, for 3D information acquisition and employing two separate, redundant, and parameter-intensive encoders for heterogeneous feature extraction, we incorporate a computationally efficient branch that performs unsupervised monocular depth estimation.
\clb{The {depth decoder features} are then directly transformed into surface normal features through a mathematically interpretable geometric feature transformation (GFT), followed by geometric feature infusion (GFI) to incorporate these features into contextual features. This process exploits the depth-to-normal relationship at the high-dimensional feature level and avoids explicitly generating and re-encoding surface normal maps. Moreover, an efficient encoder sharing strategy and a multi-scale deep supervision strategy are adopted to further minimize the trade-off between accuracy and computational complexity.}

\clb{
To comprehensively validate the effectiveness of AppiaDet, we create Appia-DAD, a drivable area detection dataset collected from diverse indoor and outdoor environments containing clutter, illumination variations, and reflective interference. In addition to the KITTI Road~\cite{Fritsch2013kitti_road} and KITTI Semantics datasets~\cite{Alhaija2018kitti_semantics}, we conduct experiments on nuScenes~\cite{nuscenes} for both drivable area detection and multi-class semantic segmentation, and further evaluate our method on the ORFD~\cite{min2022orfd} and Agricultural Off-Road datasets~\cite{zhang2026latent} to examine its effectiveness in unstructured environments. {Zero-shot experiments} on Cityscapes~\cite{cordts2016cityscapes} provide additional evidence of generalization to previously unseen driving scenes.
As shown in Fig. \ref{fig.cover_fig}(c),  AppiaDet outperforms all other state-of-the-art (SoTA) drivable area detection networks in both accuracy and \clb{computational complexity}, even when compared to SoTA multi-source networks.
We further conduct extensive ablation studies to evaluate the effectiveness of different network components and investigate the overall computational efficiency of AppiaDet through model complexity and runtime comparisons.
Furthermore, we incorporate AppiaDet into an object-goal navigation framework and deploy the network on an NVIDIA Jetson AGX Orin platform, demonstrating its practical applicability to downstream robotic systems.}

\begin{figure*}[!t]
	\centering
	\includegraphics[width=0.99\textwidth]{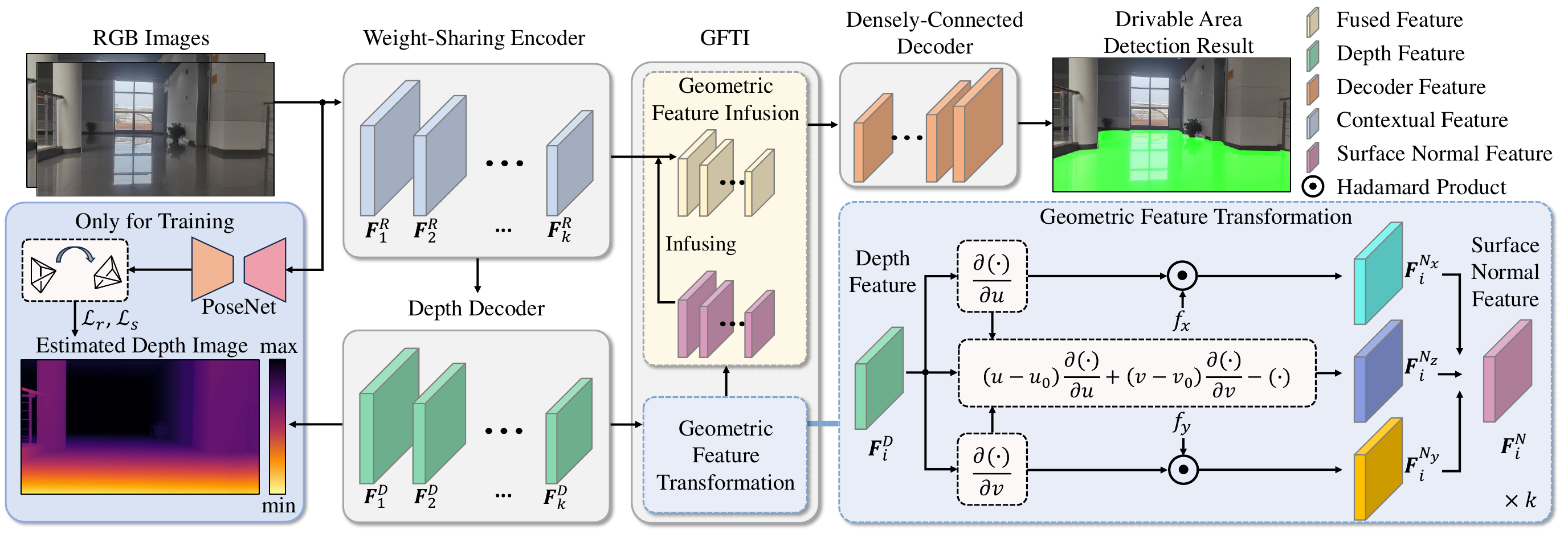}
	\caption{An overview of our proposed AppiaDet architecture.}
\label{fig.architectureure}
\end{figure*}

Our contributions can be summarized as follows:
\begin{enumerate}
\item We introduce AppiaDet, a novel single-source drivable area detection network that is robust, efficient, real-time, and deployable.
\item \clb{We propose a mathematically interpretable geometric feature transformation and infusion strategy that directly transforms {depth decoder features into surface normal features} and incorporates them into contextual features.}
\item We develop an efficient encoder sharing strategy and a multi-scale deep supervision strategy to minimize the overall trade-off between accuracy and speed in drivable area detection. 
\item \clb{We validate the effectiveness of AppiaDet across different datasets and perception tasks, and demonstrate its computational efficiency and applicability to downstream navigation and embedded robotic systems.
}
\end{enumerate}

\subsection{Article Structure}
\label{sec.structure}
The remainder of this article is organized as follows:
Sect. \ref{sec.related_work} provides an overview of SoTA drivable area detection and monocular depth estimation algorithms. Sect. \ref{sec.method} introduces the proposed AppiaDet network. Sect. \ref{sec.experiments} presents experimental results to demonstrate the superiority of our method in terms of both accuracy and speed. Finally, Sect. \ref{sec.conclusion} concludes the article and discusses potential directions for future work.

\section{Related Work}
\label{sec.related_work}

\subsection{Data-Driven Drivable Area Detection}

\label{sec.related_drivable area}
Early studies \cite{sun2019hrnet, chen2018deeplabv3+} generally utilize traditional semantic segmentation networks for drivable area detection. Building on the success of Vision Transformer (ViT) \cite{dosovitskiy2020ViT}, SegFormer \cite{xie2021segformer} introduces a multi-scale Transformer encoder that inserts convolutional layers between Transformer blocks. Instead of formulating semantic segmentation as a per-pixel classification problem, Mask2Former \cite{cheng2022mask2former} addresses this problem by decoding query features into a collection of masks. Despite its superior performance compared to previous per-pixel classification approaches, the incorporation of additional computationally intensive modules hinders its real-time capability.

Compared to single-source networks, which are often sensitive to varying environmental conditions, multi-source networks that employ two independent encoders for heterogeneous feature extraction can more effectively exploit the strengths of diverse data sources, thereby enhancing overall system robustness. The study \cite{fan2020sne} suggests that surface normals provide more informative 3D spatial cues than depth for drivable area detection, and introduced SNE-RoadSeg, the first RGB-normal feature-fusion network designed specifically for this task. Building upon this insight, the study \cite{min2022orfd} extended RGB-normal feature-fusion networks to unstructured environments and reported significant improvements in detection accuracy. The RoadFormer series \cite{li2023roadformer, huang2024roadformer+}, introduced last year, enhances heterogeneous features extraction and fusion through self-attention mechanisms. These frameworks employ distinct encoder architectures to independently extract contextual features from RGB images and geometric features from surface normal maps. Subsequently, a spatial attention mechanism is employed to recalibrate and fuse these heterogeneous features. Although prior studies \cite{fan2020sne, min2022orfd} have demonstrated the effectiveness of leveraging surface normals as one of the two data sources for drivable area detection, these normals are typically derived from depth maps generated via LiDAR point cloud projection followed by depth completion \cite{zhang2023cmx, yin2023dformer}. However, introducing an additional sensor inevitably necessitates high-precision hardware synchronization and extrinsic calibration within multi-sensor systems. Moreover, these approaches often incorporate an additional, computationally intensive encoder for geometric feature extraction, rendering them unsuitable for real-time deployment on resource-constrained hardware. To address these challenges, we design a computationally efficient branch that implicitly captures planar characteristics, thereby eliminating the need for additional data sources and enhancing the practical applicability of the proposed drivable area detection network.

\subsection{Unsupervised Monocular Depth Estimation}
\label{sec.related_depth}

In recent years, significant progress has been achieved in unsupervised monocular depth estimation, with ego-motion estimation incorporated as an auxiliary task \cite{godard2017unsupervised, zhou2017unsupervised, sun2023sc}. These frameworks \cite{zhang2020unsupervised, guizilini20203d,  song2021mlda, peng2021excavating} are typically trained on monocular video sequences by minimizing the photometric loss, which measures the difference between the reference image and the warped target image \cite{yin2018geonet, chen2019self, ranjan2019competitive}. Building on these prior works, numerous studies \cite{shim2023swindepth, peng2021excavating, zhang2022self, han2023self} have explored advanced multi-task learning frameworks. For example, MonoDepth2 \cite{godard2019digging} incorporates a minimum reprojection loss to address occlusion issues and an automasking loss to mitigate the influence of moving objects (particularly those with velocities similar to the camera), significantly improving the accuracy of unsupervised monocular depth estimation over earlier methods. With advancements in Transformer blocks and self-attention mechanisms, Lite-Mono \cite{zhang2023lite} utilizes a hybrid architecture based on both the convolutional neural network (CNN) and Transformer to effectively extract multi-scale global and local features, greatly minimizing the trade-off between accuracy and efficiency. However, these studies \cite{chen2023self, jung2021fine} remain focused on algorithmic development, and their practical integration into drivable area detection for ground vehicle applications remains an open challenge. Thus, this study primarily investigates an efficient approach to derive geometric features from the decoder of a lightweight monocular depth estimation network.

\section{Methodology}
\label{sec.method}

\subsection{Overall Framework}
\label{sec.framework}
As illustrated in Fig. \ref{fig.architectureure}, the architecture of AppiaDet consists of (1) a weight-sharing encoder that extracts contextual features from RGB images, (2) a decoder trained via unsupervised learning for monocular depth estimation, 
\clb{(3) a geometric feature transformation and infusion block that directly transforms depth decoder features into surface normal features and effectively infuses them into contextual features,} 
(4) a densely-connected decoder for binary segmentation, and (5) an auxiliary PoseNet used only in the training phase to enable unsupervised ego-motion and monocular depth estimation within the joint learning framework. 

\begin{algorithm}[!t]
    \SetAlgoLined
    \caption{AppiaDet Framework \label{alg.framework}}
    \KwIn{A pair of successive RGB video frames $\boldsymbol{I}_{t}^{R}$ (also simplified as $\boldsymbol{I}^{R}$) and $\boldsymbol{I}_{s}^{R}$}
    \KwOut{Drivable area detection result $\boldsymbol{Y}$}
    \textbf{Step 1: Contextual Feature Extraction} 
    \begin{itemize}[leftmargin=*]
    \item Extract contextual features $\mathcal{F}^R$ from $\boldsymbol{I}^{R}$ using a weight-sharing encoder;
    \item Estimate the 6-DoF camera pose transformation $\boldsymbol{P}$ from the target image $\boldsymbol{I}_{t}^{R}$ and the source image $\boldsymbol{I}_{s}^{R}$ using a PoseNet.
    \end{itemize}
    \textbf{Step 2: Depth Estimation} \\
    \begin{itemize}[leftmargin=*]
    \item
    Decode $\mathcal{F}^R$ using the depth decoder to produce multi-scale depth features $\mathcal{F}^{D}$. \\
    \end{itemize}
    \textbf{Step 3: Geometric Feature Transformation and Infusion} \\
    \begin{itemize}[leftmargin=*]
    \item Transform depth features $\mathcal{F}^{D}$ into surface normal features $\mathcal{F}^{N}$;\\
    \item Infuse $\mathcal{F}^{N}$ into $\mathcal{F}^{R}$ to obtain fused features $\mathcal{F}^F$.\\
    \end{itemize}
    \textbf{Step 4: Drivable Area Detection} \\
    \begin{itemize}[leftmargin=*]
    \item Decode the fused features $\mathcal{F}^F$ using a densely-connected decoder to generate the final multi-scale drivable area predictions 
    $\mathcal{Y}$, where $\boldsymbol{Y}=\boldsymbol{Y}_{4}$.
    \end{itemize}
\end{algorithm}

Algorithm \ref{alg.framework} presents the pseudo code of AppiaDet. A target RGB image $\boldsymbol{I}_{t}^{R} \in \mathbb{R}^{H\times W \times 3}$ (hereafter simplified as $\boldsymbol{I}^{R}$) is first fed into a shared, CNN-Transformer encoder to extract contextual features $\mathcal{F}^{R} =\{\boldsymbol{F}^{R}_{1},\dots, \boldsymbol{F}^{R}_{k}\}$, where $\boldsymbol{F}^{R}_{i} \in \mathbb{R}^{\frac{H}{2^{i}} \times \frac{W}{2^{i}} \times C_{i}}$. Meanwhile, a source RGB image $\boldsymbol{I}_{s}^{R} \in \mathbb{R}^{H\times W \times 3}$ is concatenated with the target image $\boldsymbol{I}^{R}$ and fed into a PoseNet to estimate the six-degree-of-freedom (6-DoF) camera pose transformation $\boldsymbol{P}$. The contextual features $\mathcal{F}^{R}$ are shared by both the depth estimation decoder and the drivable area detection decoder. To ensure real-time performance on resource-limited hardware, we adopt an interpretable geometric feature transformation and infusion strategy that directly leverages geometric features from the monocular depth decoder to implicitly capture planar characteristics. This strategy eliminates the need for the additional 3D spatial cue encoding process typically required in previous studies \cite{zhang2023cmx}. Specifically, the depth estimation decoder employs upsampling blocks to generate multi-scale depth feature maps $\mathcal{F}^{D} = \{\boldsymbol{F}^{D}_{1}, \dots, \boldsymbol{F}^{D}_{k}\}$, which are subsequently transformed into surface normal feature maps $\mathcal{F}^{N} = \{\boldsymbol{F}^{N}_{1}, \dots, \boldsymbol{F}^{N}_{k}\}$. These features are infused into contextual features $\mathcal{F}^{R}$, producing fused features $\boldsymbol{F}^{F}_{i} \in \mathbb{R}^{\frac{H}{2^{i}} \times \frac{W}{2^{i}} \times 1}$, which are then fed into a densely-connected decoder to generate drivable area predictions $\mathcal{Y} =\{\boldsymbol{Y}_{1},\dots, \boldsymbol{Y}_{4}\}$, with the final output $\boldsymbol{Y}=\boldsymbol{Y}_4\in \mathbb{R}^{H\times W}$.

\subsection{Geometric Feature Transformation and Infusion}
\label{sec.GFTI}
\subsubsection{Geometric Feature Transformation}
Conventional drivable area detection approaches typically employ an additional encoder to extract geometric features from surface normal maps \cite{li2023roadformer, fan2020sne}. These paradigms, nevertheless, incur substantial computational overhead, limiting real-time performance on resource-constrained platforms. 
\clb{To address this limitation, we propose a mathematically interpretable approach to directly transform {depth decoder features into surface normal features},} 
thereby implicitly capturing planar characteristics. Our objective is to establish an efficient transformation from $\boldsymbol{F}^{D}_{k}$ to $\boldsymbol{F}^{N_{x},N_{y},N_{z}}_{i}$ \footnote{$\boldsymbol{F}^{N_{x}}_{i}$, $\boldsymbol{F}^{N_{y}}_{i}$, and $\boldsymbol{F}^{N_{z}}_{i}$ denote the components of the surface normal feature map $\boldsymbol{F}^{N}_{i}$ in the $x$-, $y$-, and $z$-directions, respectively.}. Following the study \cite{feng2023d2nt}, the surface normal $\boldsymbol{n} = (n^x, n^y, n^z)^\top$ of a given 3D point $\boldsymbol{p}^C=(x, y, z)^\top$ can be estimated as follows:
\begin{equation}
	\begin{pmatrix}
	n^x \\
	n^y \\
	n^z
	\end{pmatrix}
	=
	\begin{pmatrix}
	f_x & 0 & 0 \\
	0 & f_y & 0 \\
	u-u_0 & v-v_0 & -1
	\end{pmatrix}
	\begin{pmatrix}
	\frac{\partial d}{\partial u} \\
	\frac{\partial d}{\partial v} \\
	d
	\end{pmatrix},
    \label{eq.d2nt}
\end{equation}
where $f_x$ and $f_y$ denote the focal lengths in the horizontal and vertical directions, respectively. $\left(u_0, v_0\right)^{\top}$ represents the principal point, and $d = 1/z$ denotes the inverse depth. To obtain the target depth image $\boldsymbol{I}^{D}_{t}=\boldsymbol{I}^{D}$ from $\mathcal{F}^{D}$, we apply a $1 \times 1$ convolutional layer on the depth decoder to perform channel-wise weighted regression on $\boldsymbol{F}^{D}_{i} \in \mathbb{R}^{\frac{H}{2^{i}} \times \frac{W}{2^{i}} \times C_{i}}$ \footnote{To better approximate a linear mapping, we use the lowest-level features and replace the sigmoid activation with a linear normalization, which ensures that the network output remains within the valid range of $[0, 1]$.}. This weighted feature regression process can be expressed as follows:
\begin{equation}
\underbrace{\begin{pmatrix}
    d_1 \\
    \vdots \\
    d_{M_{i}}
\end{pmatrix}}_{\boldsymbol{d}}
=
\underbrace{
\begin{pmatrix}
    a_{11} & \cdots & a_{1C_{i}} \\
    \vdots & \ddots & \vdots \\
    a_{M_{i}1} & \cdots & a_{M_{i}C_{i}}
\end{pmatrix}
}_{\boldsymbol{A}}
\underbrace{
\begin{pmatrix}
    w_1 \\
    \vdots \\
    w_{C_{i}}
\end{pmatrix}
}_{\boldsymbol{w}}
,
\label{eq.w0}
\end{equation}
where $M_i = \frac{1}{4^{i}}{HW}$ denotes the number of pixels in the depth map $\boldsymbol{I}^D_i \in \mathbb{R}^{\frac{H}{2^i} \times \frac{W}{2^i} \times 1}$, the vector $\boldsymbol{d}$ stores the depth values of $\boldsymbol{I}^D_i$, the $j$-th row of $\boldsymbol{A}$ represents the features of the $j$-th pixel in $\boldsymbol{F}^D_i$, and $\boldsymbol{w}$ contains the parameters of the $1 \times 1$ convolutional layer applied across the feature channels. Finally, the predicted low-resolution depth map $\{\boldsymbol{I}^D_1, \dots, \boldsymbol{I}^D_{k-1}\}$ are upsampled to produce the full-resolution depth map $\boldsymbol{I}^D$. According to (\ref{eq.w0}), the following relationships are established: 
\begin{equation}
\left\{
\begin{aligned}
\frac{\partial d_{j}}{\partial u} &= w_1 \frac{\partial a_{j1}}{\partial u} + \dots + 
w_{C_{i}} \frac{\partial a_{jC_{i}}}{\partial u}, \\
\frac{\partial d_{j}}{\partial v} &= w_1 \frac{\partial a_{j1}}{\partial v} + \dots + 
w_{C_{i}} \frac{\partial a_{jC_{i}}}{\partial v}.
\end{aligned}
\right.
\label{eq.line}
\end{equation}
Substituting (\ref{eq.line}) into (\ref{eq.d2nt}) results in following expressions:  
\begin{equation}
\left\{
\begin{aligned}
n_x &= \sum_{k=1}^{C_i} w_k 
\underbrace{\left( f_x \frac{\partial a_{jk}}{\partial u} \right)}_{b^x}, \\
n_y &= \sum_{k=1}^{C_i} w_k 
\underbrace{\left( f_y \frac{\partial a_{jk}}{\partial v} \right)}_{b^y}, \\
n_z &= \sum_{k=1}^{C_i} w_k 
\underbrace{\left( \left(u - u_0\right) \frac{\partial a_{jk}}{\partial u} + \left(v - v_0\right) \frac{\partial a_{jk}}{\partial v} - a_{jk} \right)}_{b^z}.
\end{aligned}
\right.
\label{eq.big}
\end{equation}
Rewriting (\ref{eq.big}) in a manner analogous to (\ref{eq.w0}) yields the following expression:
\begin{equation}
\underbrace{
\begin{pmatrix}
    n^{x,y,z}_{1} \\
    \vdots \\
    n^{x,y,z}_{M_{i}}
\end{pmatrix}
}_{\boldsymbol{n}^{x,y,z}}
=
\underbrace{
\begin{pmatrix}
    b^{x,y,z}_{11} & \cdots & b^{x,y,z}_{1C_i} \\
    \vdots & \ddots & \vdots \\
    b^{x,y,z}_{M_{i}1} & \cdots & b^{x,y,z}_{M_{i}C_i}
\end{pmatrix}
}_{\boldsymbol{B}}
\underbrace{
\begin{pmatrix}
    w_1 \\
    \vdots \\
    w_{C_{i}}
\end{pmatrix}
}_{\boldsymbol{w}},
\label{eq.n1}
\end{equation}
where the $j$-th row of $\boldsymbol{B}$ represents the features of the $j$-th pixel in $\boldsymbol{F}^{N_{x},N_{y},N_{z}}_{i}$. Therefore, applying horizontal and vertical gradient filters to the depth features $\boldsymbol{F}^D_i$ results in the transformed feature maps $\boldsymbol{F}^{N_{x},N_{y},N_{z}}_{i}$. This geometric feature transformation strategy significantly reduces the number of learnable parameters in the network, thereby improving overall system efficiency. It is important to note that the predicted depth map $\boldsymbol{I}^D$ is only required during training for the calculation of the reconstruction loss, detailed in Sect. \ref{sect.loss}, enabling the network to learn 3D spatial cues from adjacent images. However, in the inference phase, neither $\boldsymbol{I}^{D}$ nor $\boldsymbol{I}^{N}$ is needed, since our method relies solely on their corresponding geometric features. \clb{Further analysis and visualizations of the geometric relationship between depth decoder features and surface normal features are provided in the supplementary materials.} 

\subsubsection{Geometric Feature Infusion} 
We first apply a convolutional layer to squeeze $\boldsymbol{F}^{N_{x}}_{i}$, $\boldsymbol{F}^{N_{y}}_{i}$, and $\boldsymbol{F}^{N_{z}}_{i}$ into $\boldsymbol{F}^{N}_{i}$. Our proposed module then fuses heterogeneous features $\boldsymbol{F}^{N}_{i}$ and $\boldsymbol{F}^{R}_{i}$, where $\boldsymbol{F}^{N}_{i}$ capture informative planar characteristics and $\boldsymbol{F}^{R}_{i}$ provide contextual information of the entire scene. Specifically, inspired by the study \cite{li2023roadformer}, we employ a spatial attention operation, denoted as $\mathrm{SAtten}(\cdot)$, to enhance interactions between heterogeneous features, expressed as follows:
\begin{equation}
    \boldsymbol{F}_i^{C} = 
    \mathrm{SAtten}\left(\left[\boldsymbol{F}^{N}_{i}, \boldsymbol{F}^{R}_{i}\right]\right)
    \in \mathbb{R}^{\frac{H}{2^{i}} \times \frac{W}{2^{i}} \times 1},
    \label{eq.spatial_fusion}
\end{equation}
where the resulting feature map $\boldsymbol{F}_i^{C}$ enables more comprehensive feature fusion through the following expression:
\begin{equation}
    \boldsymbol{F}^{F}_{i} = 
    \mathrm{Conv}\left(\boldsymbol{F}_i^{C}  \odot
    \left[\boldsymbol{F}^{N}_{i}, \boldsymbol{F}^{R}_{i} \right]\right)
    \in \mathbb{R}^{\frac{H}{2^{i}} \times \frac{W}{2^{i}} \times C_{i}},
    \label{eq.feature_fusion}
\end{equation}
where $\mathrm{Conv}(\cdot)$ denotes a convolutional layer, $\odot$ denotes the Hadamard product operation, and the fused features $\boldsymbol{F}^{F}_{i}$ are then fed into the drivable area detection decoder. By leveraging this interpretable geometric feature transformation and integration strategy, AppiaDet markedly enhances the robustness of drivable area detection, as demonstrated in Sect. \ref{sec.comparison_with_sota}.

\subsection{Encoder Sharing and Multi-Scale Deep Supervision}
\label{sec.encoder}

Instead of employing separate encoders for monocular depth estimation and drivable area detection, adopting an encoder-sharing strategy can significantly reduce computational complexity. The shared features obtained by this approach are richer in contextual information than those extracted solely for semantic segmentation, resulting in a substantial improvement in the accuracy of drivable area detection. Given the efficiency of Lite-Mono \cite{zhang2023lite}, we utilize two of its key components: consecutive dilated convolution blocks and local-global feature interaction blocks. The former aggregates cross-scale contextual information via atrous convolution, while the latter employs self-attention mechanisms to strengthen global dependencies in feature maps. Given input features $\boldsymbol{X}$, these two blocks produce the output features $\boldsymbol{O}$ through:
\begin{equation}
    \left\{
    \begin{aligned}
        \boldsymbol{O} &= \mathrm{Conv}(\mathrm{Conv}(\mathrm{BatchNorm}(\mathrm{Atrous}(\boldsymbol{X})))) + \boldsymbol{X},\\
        \boldsymbol{O} &= \mathrm{Conv}(\mathrm{Conv}(\mathrm{LayerNorm}(\mathrm{Atten}(\boldsymbol{X})))) + \boldsymbol{X},
    \end{aligned}
    \right.
\end{equation} 
where $\mathrm{BatchNorm}$ and $\mathrm{LayerNorm}$ denote the BatchNorm and LayerNorm operations, respectively, $\mathrm{Atrous}$ represents atrous convolution increasing receptive fields, and $\mathrm{Atten}$ denotes the self-attention mechanism with residual connections.

Additionally, the inter-scale densely-connected decoder has proven highly effective for drivable area detection \cite{fan2020sne}. In this article, we introduce two technical contributions to further enhance its performance. First, to improve the final prediction results, a densely-connected cross-scale upsampling module is applied to the highest-resolution input of the final feature extraction module, enabling direct interaction with features from deeper layers. The convolutional layer in the feature extraction module consists of a 3$\times$3 convolution with a stride of 1 and a 1$\times$1 convolution with a stride of 1, and the upsampling module comprises an upsampling function and a 1$\times$1 convolution. Both modules use Gaussian error linear unit (GeLU) as the activation function. Second, similar to the cross-scale depth estimation mechanism in the depth decoder, our segmentation decoder also generates multi-level outputs. This design enables the multi-level feature extraction modules to learn more informative features related to drivable areas. The output from the final feature extraction module represents the most accurate drivable area detection result, while multi-level intermediate outputs are leveraged for deep supervision.

\subsection{Loss Functions}
\label{sect.loss}

The framework is primarily trained with a pixel-wise multi-scale cross-entropy loss $\mathcal{L}_{ce}$, while a reconstruction loss $\mathcal{L}_{r}$ and a smooth loss $\mathcal{L}_{s}$ are also incorporated to train the auxiliary unsupervised monocular depth estimation network. Thus, the overall training objective $\mathcal{L}$ is expressed as follows:
\begin{equation}
    \mathcal{L} = \mathcal{L}_{ce} + \mathcal{L}_{r} + \lambda_{s}\mathcal{L}_{s},
    \label{eq.wholeLoss}
\end{equation}
where $\lambda_{s}$ is empirically set to $1 \times 10^{-3}$, adhering to the settings presented in the previous studies \cite{zhang2023lite, godard2019digging}. 
Given multi-scale predictions $\mathcal{Y} =\{\boldsymbol{Y}_{1},\dots, \boldsymbol{Y}_{4}\}$ and the drivable area ground truth $ \boldsymbol{\hat{Y}}$, $\mathcal{L}_{ce}$ can be calculated for each valid pixel $\boldsymbol{p}$ using the following expression:
\begin{equation}
    \mathcal{L}_{ce}(\boldsymbol{\hat{Y}}, \mathcal{Y})
    = - 
    \sum_{i=1}^{4}\sum_{\boldsymbol{p}} \boldsymbol{\hat{Y}}(\boldsymbol{p}) \log(\boldsymbol{Y}_{i}(\boldsymbol{p})),
\end{equation}
The reconstruction loss $\mathcal{L}_{r}$ is expressed as follows:
\begin{equation}
    \mathcal{L}_{r}(
    \boldsymbol{I}^R_{s \rightarrow t}, 
    \boldsymbol{I}^R_t)
    = \mu \, \min_{\boldsymbol{I}^R_s}
    \mathcal{L}_{p}(\boldsymbol{I}^R_{s \rightarrow t}, 
    \boldsymbol{I}^R_t), 
\end{equation}
where 
\begin{equation}
    \mu = 
    \left[\min_{\boldsymbol{I}^R_s} 
    \mathcal{L}_{p}(\boldsymbol{I}^R_s, \boldsymbol{I}^R_t) > 
    \min_{\boldsymbol{I}^R_s}
    \mathcal{L}_{p}
    (\boldsymbol{I}^R_{s \rightarrow t}, 
    \boldsymbol{I}^R_t)\right]\in \{0,1\}
\end{equation}
is a binary auto-masking indicator used to filter out pixels in dynamic regions, and the photometric loss
\begin{equation}
\begin{aligned}
\mathcal{L}_p &= \sum_{\boldsymbol{p}} \frac{\alpha}{2} \left[1-\mathrm{SSIM}\left(\boldsymbol{I}^R_t(\boldsymbol{p}), \boldsymbol{I}^R_{s \rightarrow t}(\boldsymbol{p})\right)\right] \\
&\phantom{=} +(1-\alpha)\bigl\|\boldsymbol{I}^R_t(\boldsymbol{p})-\boldsymbol{I}^R_{s \rightarrow t}(\boldsymbol{p})\bigr\|_1,
\end{aligned}
\end{equation}
combines an L1 loss with a structural similarity index measure (SSIM) term to enforce the photometric consistency between the target image and the warped source image $\boldsymbol{I}^R_{s \rightarrow t}$, with $\alpha$ empirically set to $0.85$ following prior studies \cite{zhang2023lite, godard2019digging}. 
The smoothness loss $\mathcal{L}_s$ is expressed as follows:
\begin{equation}
\begin{aligned}
\mathcal{L}_s
&= \sum_{\boldsymbol{p}}(\bigl\|\nabla_{u} \boldsymbol{I}^D_t(\boldsymbol{p})\bigr\|_1 e^{-\bigl\|\nabla_{u} \boldsymbol{I}^R_t(\boldsymbol{p})\bigr\|_1} \\
&\phantom{=} + \bigl\|\nabla_{v} \boldsymbol{I}^D_t(\boldsymbol{p})\bigr\|_1 e^{-\bigl\|\nabla_{v} \boldsymbol{I}^R_t(\boldsymbol{p})\bigr\|_1}),
\end{aligned}
\end{equation}
where $\nabla_u$ and $\nabla_v$ denote the horizontal and vertical gradient operators, respectively. This loss encourages depth smoothness in texture-less regions while preserving sharp edges guided by image gradients.

\begin{table}[t]
    \settablefont
    \centering
    \caption{
        Quantitative comparisons among SoTA drivable area detection networks on the Appia-DAD dataset.
    }
    \label{tab.robot}
    \setlength{\tabcolsep}{0.3em}
    \begin{tabular}{l|c | c c c c c}
        \toprule
        Networks & Input & IoU (\%) $\uparrow$ & Fsc (\%) $\uparrow$ & Acc (\%) $\uparrow$ & Pre (\%) $\uparrow$ & Rec (\%) $\uparrow$ \\
        \hline
        \hline
        DeepLabv3+ \cite{chen2018deeplabv3+} & RGB & 58.07 & 73.48 & 87.92 & 83.57 & 65.56 \\
        SegFormer \cite{xie2021segformer} & RGB & 62.29 & 76.76 & 85.87 & 66.14 & 91.44 \\
        ConvNeXt \cite{liu2022convnext} & RGB & 70.09 & 82.41 & 89.18 & 70.39 & 99.40 \\
        MaskFormer \cite{cheng2021maskfomer} & RGB & 72.23 & 83.88 & 90.26 & 72.58 & 99.34 \\
        \hline
        RTFNet \cite{sun2019rtfnet} & RGB-D & 18.12 & 30.69 & 54.21 & 24.92 & 39.94 \\
        FuseNet \cite{hazirbas2017fusenet} & RGB-D & 22.22 & 36.35 & 53.89 & 27.98 & 51.89 \\
        MFNet \cite{ha2017mfnet} & RGB-D & 56.96 & 72.58 & 81.52 & 58.22 & 96.36 \\
        SNE-RoadSeg \cite{fan2020sne} & RGB-N & 64.44 & 78.37 & 87.63 & 70.44 & 88.32 \\
        CMX \cite{zhang2023cmx} & RGB-D & 80.09 & 88.94 & 93.68 & 80.38 & 99.55 \\
        DFormer \cite{yin2023dformer} & RGB-D & 71.98 & 83.71 & 90.11 & 72.21 & \textbf{99.56} \\
        RoadFormer+ \cite{huang2024roadformer+} & RGB-N & 73.96 & 85.03 & 92.17 & 82.99 & 87.17 \\
        \hline
        \rowcolor{gray!30}
        \textbf{AppiaDet (Ours)} & RGB & \textbf{81.91} & \textbf{90.06} & \textbf{94.65} & \textbf{85.26} & 95.42 \\
        \bottomrule
    \end{tabular}
\end{table}

\begin{figure*}[!t]
	\centering
	\includegraphics[width=0.99\textwidth]{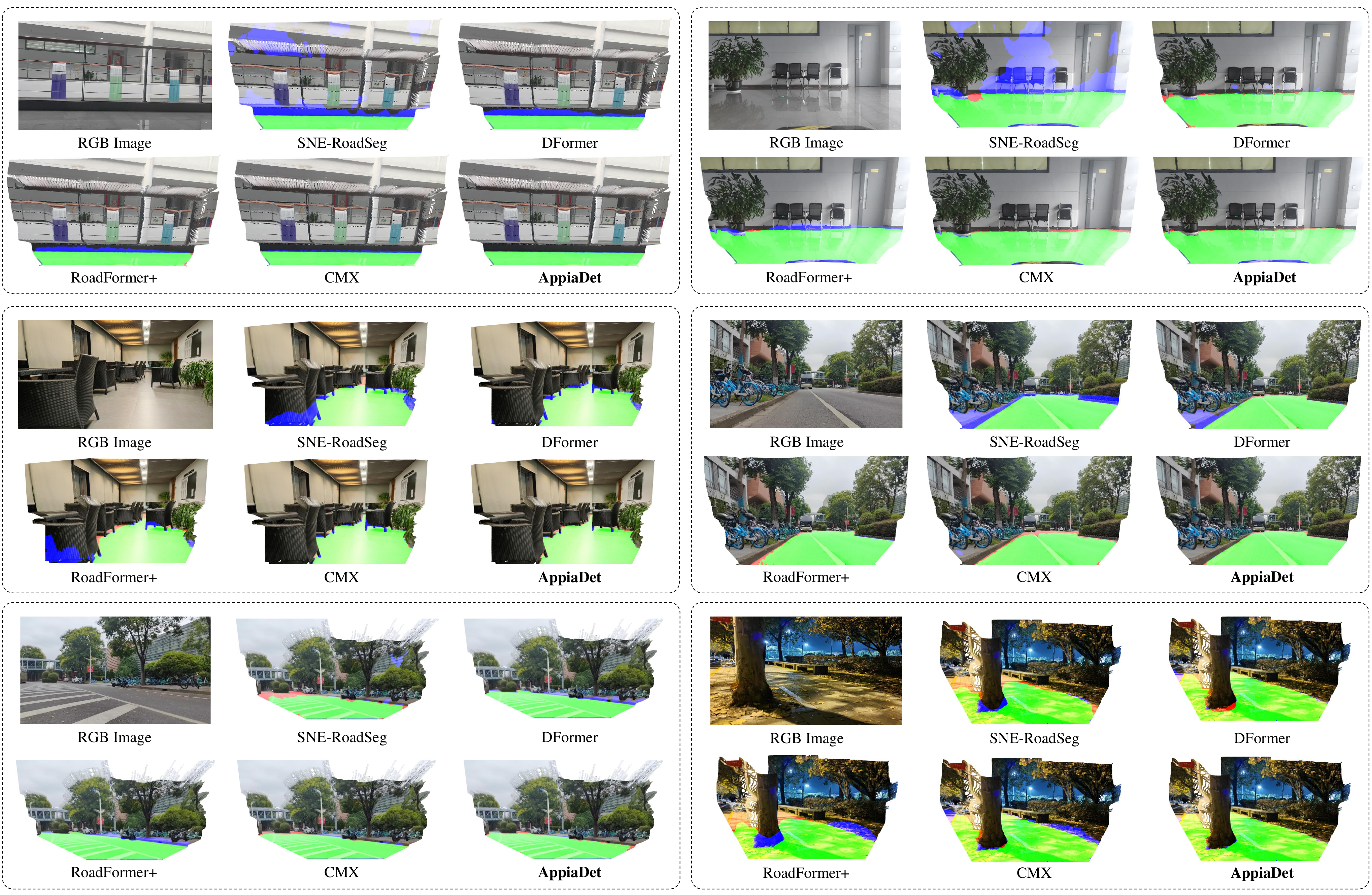}
	\caption{Qualitative comparisons among SoTA drivable area detection networks on the Appia-DAD dataset. The results are visualized with true-positive classifications in green, false-positive in blue, and false-negative in red.}
	\label{fig.robot}
\end{figure*}

\begin{table}[t]
    \settablefont
    \centering
    \caption{
        Quantitative comparisons among SoTA drivable area detection networks on the KITTI Road dataset. Results for single-source and multi-source baselines are taken from~\cite{wu2024sg_roadseg}, whose evaluation protocol is also adopted.
    }
    \label{tab.kitti_road}
    \setlength{\tabcolsep}{0.3em}
    \begin{tabular}{l|c | c c c c c}
        \toprule
        Networks & Input & IoU (\%) $\uparrow$ & Fsc (\%) $\uparrow$ & Acc (\%) $\uparrow$ & Pre (\%) $\uparrow$ & Rec (\%) $\uparrow$ \\
        \hline
        \hline
        DeepLabv3+ \cite{chen2018deeplabv3+} & RGB & 84.68 & 90.59 & 95.22 & 91.52 & 91.00 \\
        HRNet \cite{sun2019hrnet} & RGB & 75.61 & 84.87 & 89.99 & 81.97 & 92.53 \\
        BiSeNet V2 \cite{yu2021bisenetv2} & RGB & 67.84 & 79.04 & 84.28 & 77.26 & 90.08 \\
        DDRNet \cite{pan2022ddrnet} & RGB & 73.78 & 83.57 & 88.99 & 80.71 & 91.61 \\
        \hline
        FuseNet \cite{hazirbas2017fusenet} & RGB-D & 83.36 & 90.49 & 94.06 & 87.13 & 96.08 \\
        MFNet \cite{ha2017mfnet} & RGB-D & 93.23 & 96.13 & 98.04 & 96.79 & 96.06 \\
        RTFNet \cite{sun2019rtfnet} & RGB-D & 95.07 & 97.40 & 98.56 & 97.65 & 97.25 \\
        SNE-RoadSeg \cite{fan2020sne} & RGB-N & 95.22 & 97.41 & 98.61 & 97.59 & 97.49 \\
        OFF-Net \cite{min2022orfd} & RGB-N & 89.40 & 93.74 & 96.58 & 93.33 & 94.75 \\
        SG-RoadSeg \cite{wu2024sg_roadseg} & Stereo & 95.74 & 97.77 & 98.76 & 97.52 & \textbf{98.09} \\
        \hline
        \rowcolor{gray!30}
        \textbf{AppiaDet (Ours)} & RGB & \textbf{95.97} & \textbf{97.92} & \textbf{98.79} & \textbf{98.32} & 97.54 \\
        \bottomrule
    \end{tabular}
\end{table}

\begin{table}[t]
    \settablefont
    \centering
    \caption{
        Quantitative comparisons among SoTA drivable area detection networks on the KITTI Semantics dataset. Results for single-source and multi-source baselines are taken from~\cite{wu2024sg_roadseg}, whose evaluation protocol is also adopted.
    }
    \label{tab.kitti_semantics}
    \setlength{\tabcolsep}{0.3em}
    \begin{tabular}{l|c | c c c c c}
        \toprule
        Networks & Input & IoU (\%) $\uparrow$ & Fsc (\%) $\uparrow$ & Acc (\%) $\uparrow$ & Pre (\%) $\uparrow$ & Rec (\%) $\uparrow$ \\
        \hline
        \hline
        DeepLabv3+ \cite{chen2018deeplabv3+} & RGB & 66.43 & 75.24 & 88.36 & 88.32 & 73.49 \\
        HRNet \cite{sun2019hrnet} & RGB & 77.81 & 86.47 & 90.36 & 85.07 & 90.62 \\
        BiSeNet V2 \cite{yu2021bisenetv2} & RGB & 76.21 & 85.47 & 89.99 & 84.83 & 87.44 \\
        DDRNet \cite{pan2022ddrnet} & RGB & 75.88 & 85.35 & 89.11 & 83.20 & 91.25 \\
        \hline
        FuseNet \cite{hazirbas2017fusenet} & RGB-D & 37.05 & 53.31 & 54.82 & 65.48 & 69.92 \\
        MFNet \cite{ha2017mfnet} & RGB-D & 90.22 & 94.57 & 96.44 & 94.36 & 95.06 \\
        RTFNet \cite{sun2019rtfnet} & RGB-D & 84.08 & 90.91 & 94.17 & 93.51 & 89.28 \\
        SNE-RoadSeg \cite{fan2020sne} & RGB-N & 92.88 & 96.13 & 97.50 & 96.58 & 95.89 \\
        OFF-Net \cite{min2022orfd} & RGB-N & 88.33 & 93.30 & 95.57 & 93.37 & 93.76 \\
        SG-RoadSeg \cite{wu2024sg_roadseg} & Stereo & 93.93 & 96.75 & 97.88 & 97.01 & \textbf{96.72} \\
        \hline
        \rowcolor{gray!30}
        \textbf{AppiaDet (Ours)} & RGB & \textbf{94.49} & \textbf{97.13} & \textbf{98.35} & \textbf{98.15} & 96.19 \\
        \bottomrule
    \end{tabular}
\end{table}

\section{Experiments}
\label{sec.experiments}

\subsection{Datasets, Evaluation Metrics, and Implementation Details}
\label{sec.exp_setup}

\clb{The experiments are conducted on datasets covering structured driving scenes, indoor and outdoor robotic environments, and unstructured off-road scenarios. We evaluate both binary drivable area detection and multi-class semantic segmentation to examine the effectiveness of the proposed geometric feature transformation across different perception tasks. The datasets are summarized as follows:}

\begin{itemize}

\item \textbf{Appia-DAD Dataset}: A wheeled bipedal robot is used to collect data across diverse indoor and outdoor scenarios, particularly those with cluttered objects, varying illumination conditions, or reflective interference. Video sequences are captured using a MindVision SUA202GC global-shutter CMOS camera. \clb{Appia-DAD contains 10 video sequences, from which 35 target images are selected and manually annotated in each sequence}, resulting in 350 annotated images with a resolution of 1,920 $\times$ 1,200 pixels. \clb{Five complete sequences are used for training and the remaining five sequences are reserved exclusively for testing, resulting in 175 annotated images in each split. For self-supervised monocular depth estimation, one preceding and one subsequent RGB frame are retained for each target image, with median temporal offsets of 200.89 ms and 201.21 ms, respectively.}

\item \textbf{KITTI Road}~\cite{Fritsch2013kitti_road}: This dataset includes 289 RGB images with corresponding ground-truth semantic annotations. The dataset contains various road scene categories: (1) urban marked (UM), (2) urban multiple marked (UMM), and (3) urban unmarked (UU). We follow the study~\cite{wu2024sg_roadseg} to divide the dataset into training and test sets. \clb{For self-supervised monocular depth estimation, the preceding and subsequent frames are obtained from KITTI Raw~\cite{kittiraw}, which provides temporally continuous images at approximately 10 Hz, corresponding to an inter-frame interval of 100 ms.}

\item \textbf{KITTI Semantics}~\cite{Alhaija2018kitti_semantics}: This dataset contains 200 RGB images with corresponding ground-truth semantic annotations across 19 classes. In our experiments, these classes are categorized into two groups: drivable and non-drivable. The dataset is divided into training and test sets according to the study~\cite{wu2024sg_roadseg}. \clb{The corresponding temporal images from KITTI Raw~\cite{kittiraw} are used for auxiliary self-supervised monocular depth estimation.}

\clb{
\item \textbf{nuScenes}~\cite{nuscenes}: We follow the official split containing 700 training sequences and 150 validation sequences. The training set provides 28,130 annotated front-camera target images with corresponding neighboring frames for temporal self-supervision, while 6,019 front-camera images from the official validation split are used for final evaluation, since the ground-truth semantic annotations of the official test split are not publicly available. The original images are resized from 1,600 $\times$ 900 pixels to 512 $\times$ 288 pixels. Following the temporal data processing adopted in Dynamo-Depth~\cite{sun2023dynamo}, we utilize consecutive front-camera frames for self-supervised monocular depth estimation, with an approximate inter-frame interval of 100 ms.
Since nuScenes does not directly provide dense 2D semantic
annotations for camera images, we construct image-level
semantic labels by projecting the point-wise annotations
from nuScenes-lidarseg onto the front-camera image plane.
Specifically, we aggregate labeled LiDAR points from five
consecutive keyframes and transform them into the current
camera coordinate system using the provided calibration
parameters and ego poses to compensate for ego motion.
Conservative morphological operations are subsequently
applied to obtain denser semantic annotations. For
multi-class semantic segmentation, we adopt the official
16-class nuScenes-lidarseg taxonomy. For binary drivable
area detection, the drivable surface class is treated as
drivable, while the other valid semantic classes are
treated as background. Evaluation is performed on valid
original LiDAR-projected annotations, with unlabeled
pixels excluded. Further implementation details are
provided in the supplementary materials.

\item \textbf{ORFD}~\cite{min2022orfd}: This off-road freespace detection benchmark contains 12,198 RGB images and corresponding LiDAR point clouds collected from woodland, farmland, grassland, and countryside environments under diverse weather and illumination conditions. We follow the official training, validation, and test splits, together with the evaluation protocols provided by the original study~\cite{min2022orfd}. The input images are resized to 640 $\times$ 320 pixels, and the predicted segmentation maps are resized to the original resolution of 1,280 $\times$ 720 pixels for evaluation.
Since the released ORFD dataset does not provide the consecutive RGB frames required for our self-supervised monocular depth objective, the monocular depth branch is initialized using the model pretrained on KITTI and remains frozen throughout ORFD training. Only the freespace-detection head is optimized using the ORFD annotations. This setting further enables us to evaluate the effectiveness of the learned geometric features when transferred from structured driving scenes to unstructured off-road environments.

\item \textbf{Agricultural Off-Road}~\cite{zhang2026latent}: This dataset contains RGB images collected from agricultural machinery in unstructured field-road environments under diverse illumination and dust conditions. The original images have a resolution of 1,920 $\times$ 1,080 pixels. We utilize 251 annotated images covering 11 semantic classes: background, buffer road, car, crop, ditch, farmer, harvester header, obstacle, plants, road, and tree trunk. Specifically, 201 images from 34 recording sequences are used for training, while 50 images from the remaining 26 sequences are reserved for evaluation. Images from the same recording sequence are assigned exclusively to one split to avoid temporal overlap between training and evaluation. For self-supervised monocular depth estimation, the dataset also provides preceding and subsequent RGB frames with temporal offsets of approximately 200 ms from the corresponding target images. The input images are resized to 896 $\times$ 512 pixels for multi-class semantic segmentation.

\item \textbf{Cityscapes}~\cite{cordts2016cityscapes}: This dataset provides stereo images with a resolution of 2,048 $\times$ 1,024 pixels and corresponding semantic annotations across 34 classes. We categorize the annotations into drivable and non-drivable regions for binary drivable area detection. To evaluate zero-shot generalization, the networks trained on nuScenes are directly evaluated on the 500 images from the official Cityscapes validation split without additional fine-tuning. The input images are resized to 512 $\times$ 256 pixels. For the competing RGB-D networks, depth maps are obtained from the stereo disparity data provided by Cityscapes. Since this experiment is conducted in a zero-shot setting, no consecutive RGB frames from Cityscapes are required for training.

}

\end{itemize}

Following the experiments presented in the study~\cite{fan2020sne}, we quantify the performance of binary drivable area detection using accuracy (Acc), precision (Pre), recall (Rec), F1-score (Fsc), and IoU~\cite{Fritsch2013kitti_road}. \clb{For multi-class semantic segmentation, we additionally report mean IoU (mIoU), mean accuracy (mAcc), mean F-score (mFsc), and mean precision (mPrec).}

\clb{
\textbf{Training Details}: The Adam optimizer is employed with an initial learning rate of 1 $\times$ 10\textsuperscript{-3}, except for multi-class semantic segmentation on nuScenes and Agricultural Off-Road, where the initial learning rate is set to 6 $\times$ 10\textsuperscript{-5}. All networks are trained using a batch size of 4. For Appia-DAD, KITTI Road, KITTI Semantics, and Agricultural Off-Road, the networks are trained for up to 100 epochs, with the learning rate reduced by a factor of 0.5 every 50 epochs. For the larger nuScenes and ORFD datasets, training is conducted for up to 30 epochs, with the learning rate reduced by a factor of 0.5 every 10 epochs.

For Appia-DAD, KITTI, nuScenes, and Agricultural Off-Road, a fixed 5\% subset of the training images is held out for model validation. ORFD uses its official validation split. Training terminates if the validation IoU, or mIoU for multi-class semantic segmentation, does not improve for 10 consecutive epochs, and the checkpoint with the highest validation performance is retained for final evaluation. During training, random horizontal flipping is applied with a probability of 0.5, together with photometric distortion to improve robustness to illumination and color variations. The photometric augmentation includes brightness adjustments within [-32,32], contrast and saturation scaling within [0.5,1.5], and hue adjustments within [-18,18], each applied with a probability of 0.5. These transformations are applied to the input RGB images without modifying the corresponding semantic annotations. Further details on camera intrinsic adjustment and multi-scale photometric reconstruction are provided in the supplementary materials.

\textbf{Input Modalities}: For fair comparisons, the input modalities of the competing networks follow their original designs. On Appia-DAD and Agricultural Off-Road, the RGB-D baselines use depth maps predicted by DepthAnything~\cite{yang2024depth}. On KITTI and nuScenes, the depth maps are generated by projecting LiDAR points onto the image plane, followed by morphological interpolation~\cite{ku2018defense}. For ORFD, the depth maps are obtained from the official dataset, while the Cityscapes depth maps are generated from the provided stereo disparity data. 
\clb{Regardless of their sources, all depth maps are normalized before being fed into the RGB-Depth (RGB-D) baselines.}
The RGB-Normal (RGB-N) baselines use surface normal maps converted from the corresponding depth maps following the depth-to-normal transformation~\cite{feng2023d2nt}. SG-RoadSeg utilizes the corresponding stereo image pairs. In contrast, AppiaDet only requires RGB input during inference, while neighboring RGB frames are employed to construct the auxiliary self-supervised monocular depth objective during training. Additional comparisons using geometric inputs obtained from DepthAnything and Lite-Mono-8M are provided in the supplementary materials.

}

\begin{figure*}[!t]
	\centering
	\includegraphics[width=0.99\textwidth]{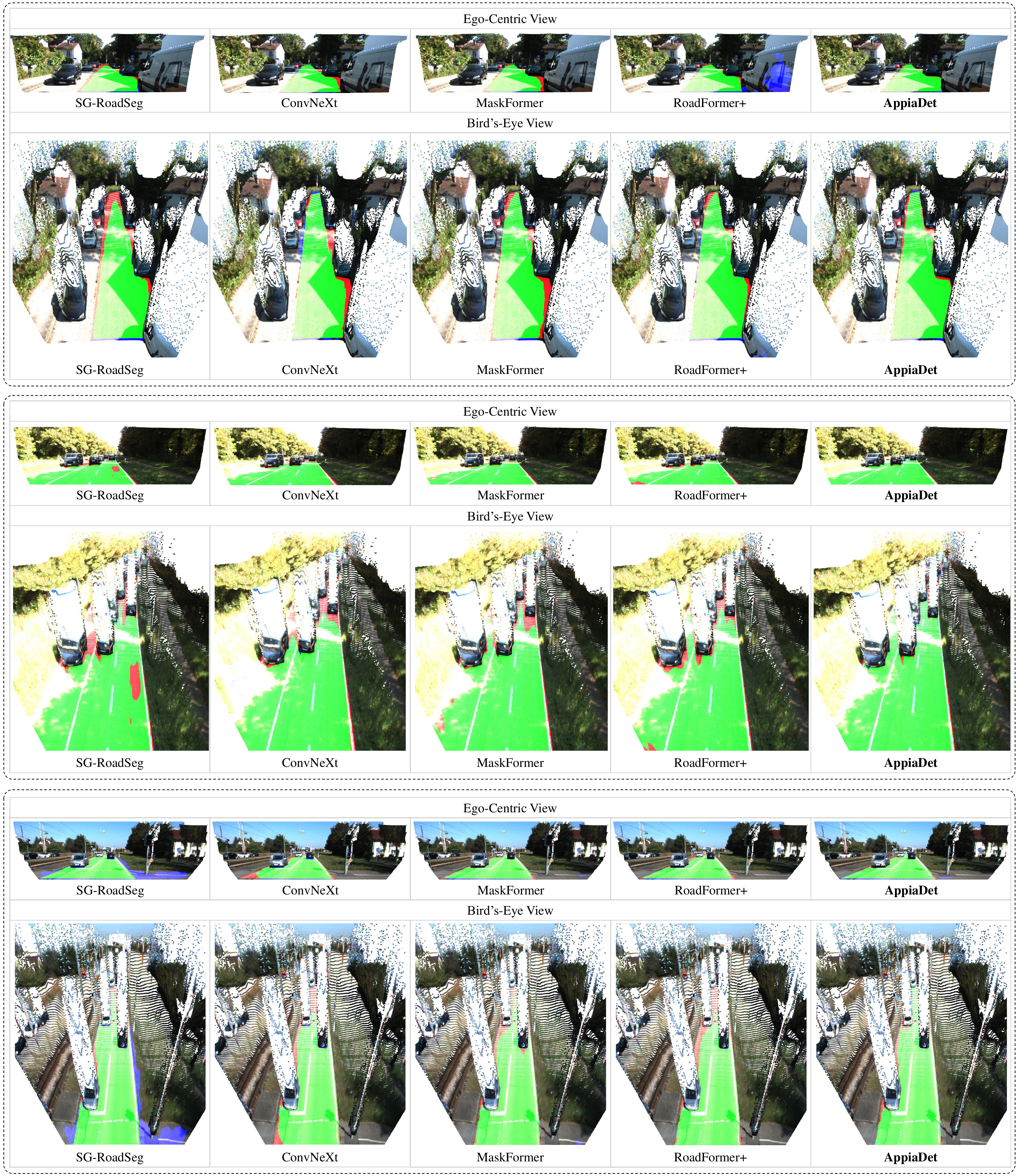}
	\caption{Qualitative comparisons among SoTA drivable area detection networks on the KITTI dataset. The results are visualized with true-positive classifications in green, false-positive in blue, and false-negative in red.}
	\label{fig.kitti}
\end{figure*}

\subsection{Comparison with State-of-the-Art Methods}
\label{sec.comparison_with_sota}

\subsubsection{Drivable Area Detection on Appia-DAD and KITTI}
The quantitative results on the Appia-DAD, KITTI Road, and KITTI Semantic datasets are presented in Tables \ref{tab.robot}, \ref{tab.kitti_road}, and \ref{tab.kitti_semantics}, respectively. Our proposed AppiaDet achieves the highest IoU and F1-scores across all three datasets. 
\clb{Due to the increased complexity of our created Appia-DAD dataset, AppiaDet achieves significantly better performance compared to previous methods. This underscores the importance of developing new datasets that contain diverse indoor and outdoor scenarios. 
On Appia-DAD, AppiaDet achieves an IoU of 81.91\% and an F1-score of 90.06\%, compared with 80.09\% and 88.94\% for CMX, respectively.
Notably, AppiaDet achieves IoU comparable to CMX while using approximately 36 times fewer learnable parameters, highlighting its superior efficiency and practical applicability.
On KITTI Road and KITTI Semantics, AppiaDet achieves 95.97\% and 94.49\% IoU, respectively. Since the strongest competing methods already achieve 95.74\% and 93.93\% IoU on these two benchmarks, the remaining performance headroom is relatively limited.
We therefore further evaluate AppiaDet on nuScenes and more challenging off-road datasets to examine its effectiveness beyond these segmentation benchmarks that are relatively small in scale.}

The qualitative results on the Appia-DAD and KITTI datasets are presented in Figs. \ref{fig.robot} and \ref{fig.kitti}, respectively. AppiaDet demonstrates strong robustness across diverse indoor and outdoor scenarios, particularly in unstructured environments with dense clutter and low-illumination conditions.

\clb{
\subsubsection{\clb{Segmentation Results on nuScenes}}
Compared with the KITTI datasets, nuScenes provides a substantially larger evaluation setting with more diverse illumination conditions, weather conditions, and traffic configurations. We first investigate multi-class semantic segmentation to evaluate the generality of the geometric feature transformation beyond binary drivable area detection. The quantitative comparisons are presented in Table~\ref{tab.nuscenes_semantic}. AppiaDet achieves the highest mIoU of 76.73\%, outperforming DFormer at 74.48\%, RoadFormer+ at 71.93\%, and CMX at 71.58\%. It also achieves an mAcc of 87.62\% and an mFscore of 86.11\%. These results demonstrate the effectiveness of the proposed geometric feature transformation in a more challenging multi-class segmentation task.

\begin{table}[t]
    \settablefont
    \centering
    \caption{
        Quantitative comparisons among networks for semantic segmentation on the nuScenes dataset.
    }
    \label{tab.nuscenes_semantic}
    \setlength{\tabcolsep}{0.5em}
    \begin{tabular}{l|c | c c c c}
        \toprule
        Networks & Input & mIoU (\%) $\uparrow$ & mAcc (\%) $\uparrow$ & mFsc (\%) $\uparrow$ & mPre (\%) $\uparrow$ \\
        \hline
        \hline
        DeepLabv3+ & RGB & 55.17 & 69.42 & 68.80 & 68.29 \\
        SegFormer & RGB & 62.12 & 74.80 & 74.00 & 73.38 \\
        ConvNeXt & RGB & 63.16 & 76.59 & 75.79 & 75.36 \\
        MaskFormer & RGB & 68.88 & 79.39 & 79.62 & 80.38 \\
        \hline
        RTFNet & RGB-D & 37.38 & 51.11 & 52.67 & 54.69 \\
        FuseNet & RGB-D & 42.02 & 61.52 & 57.05 & 53.93 \\
        MFNet & RGB-D & 49.81 & 63.07 & 65.95 & 69.61 \\
        SNE-RoadSeg & RGB-N & 60.83 & 74.34 & 72.58 & 70.99 \\
        CMX & RGB-D & 71.58 & 78.56 & 81.63 & 85.13 \\
        DFormer & RGB-D & 74.48 & 83.78 & 84.86 & \textbf{86.16} \\
        RoadFormer+ & RGB-N & 71.93 & 81.60 & 82.78 & 84.10 \\
        \hline
        \rowcolor{gray!30}
        \textbf{AppiaDet (Ours)} & RGB & \textbf{76.73} & \textbf{87.62} & \textbf{86.11} & 84.74 \\
        \bottomrule
    \end{tabular}
\end{table}

We further convert the semantic annotations into drivable and non-drivable regions to evaluate drivable area detection on the same dataset. As shown in Table~\ref{tab.nuscenes_dad}, AppiaDet achieves an IoU of 96.95\%, compared with 94.07\% for DFormer and 93.66\% for CMX. The additional results on nuScenes demonstrate a more pronounced performance advantage than that observed {on the KITTI dataset, which is relatively small in scale.}

\begin{table}[t]
    \settablefont
    \centering
    \caption{
        Quantitative comparisons among networks for drivable area detection on the nuScenes dataset.
    }
    \label{tab.nuscenes_dad}
    \setlength{\tabcolsep}{0.8em}
    \begin{tabular}{l|c | c c c c}
        \toprule
        Networks & Input & IoU (\%) $\uparrow$ & Fsc (\%) $\uparrow$ & Pre (\%) $\uparrow$ & Rec (\%) $\uparrow$ \\
        \hline
        \hline
        DeepLabv3+ & RGB & 84.77 & 91.76 & 87.90 & 95.98 \\
        SegFormer & RGB & 87.71 & 93.45 & 95.70 & 91.31 \\
        ConvNeXt & RGB & 89.63 & 94.53 & 93.93 & 95.13 \\
        MaskFormer & RGB & 93.44 & 96.61 & 96.65 & 96.57 \\
        \hline
        RTFNet & RGB-D & 80.96 & 89.48 & 88.71 & 90.26 \\
        FuseNet & RGB-D & 82.81 & 90.60 & 92.26 & 89.00 \\
        MFNet & RGB-D & 85.20 & 92.01 & 88.39 & 95.93 \\
        SNE-RoadSeg & RGB-N & 86.13 & 92.55 & 90.36 & 94.84 \\
        CMX & RGB-D & 93.66 & 96.73 & 96.71 & 96.74 \\
        DFormer & RGB-D & 94.07 & 96.95 & 97.10 & 96.79 \\
        RoadFormer+ & RGB-N & 90.23 & 94.87 & 95.29 & 94.44 \\
        \hline
        \rowcolor{gray!30}
        \textbf{AppiaDet (Ours)} & RGB & \textbf{96.95} & \textbf{98.45} & \textbf{98.15} & \textbf{98.75} \\
        \bottomrule
    \end{tabular}
\end{table}

\subsubsection{Evaluation on Unstructured Off-Road Environments}

We further investigate the effectiveness of AppiaDet on the ORFD and Agricultural Off-Road datasets. Unlike the structured driving scenes on KITTI dataset, these datasets contain diverse off-road environments with irregular surface structures. The proposed GFT exploits the local relationship between inverse-depth gradients and surface normals, rather than {fitting a single global plane to the entire scene}. The transformed geometric features are subsequently infused into contextual features for segmentation.

On ORFD, the monocular depth branch is pretrained on KITTI and remains frozen during training, while only the segmentation head is optimized with ORFD annotations. As shown in Table~\ref{tab.orfd}, AppiaDet achieves an IoU of 85.05\%, an F1-score of 91.92\%, and a precision of 92.84\%, outperforming OFF-Net on all three metrics. Moreover, AppiaDet contains only 3.9 million parameters, compared with 25.2 million for OFF-Net and 201.3 million for SNE-RoadSeg. Since the depth branch is not adapted to ORFD, these results further demonstrate that geometric features learned from structured driving scenes remain informative in unstructured off-road environments.

\begin{table}[t]
    \settablefont
    \centering
    \caption{
        Quantitative comparison on the ORFD off-road freespace detection benchmark. For AppiaDet, the monocular depth branch is pretrained on KITTI and frozen during ORFD training; only the freespace-detection head is optimized on ORFD.
    }
    \label{tab.orfd}
    \setlength{\tabcolsep}{0.3em}
    \begin{tabular}{l|c | c c c c c}
        \toprule
        Networks & Input & Pre (\%) $\uparrow$ & Rec (\%) $\uparrow$ & Fsc (\%) $\uparrow$ & IoU (\%) $\uparrow$ & Params (M) $\downarrow$ \\
        \hline
        \hline
        FuseNet & RGB-D & 74.5 & 85.2 & 79.5 & 66.0 & 50.0 \\
        SNE-RoadSeg & RGB-N & 86.7 & 92.7 & 89.6 & 81.2 & 201.3 \\
        OFF-Net & RGB-N & 86.6 & \textbf{94.3} & 90.3 & 82.3 & 25.2 \\
        \hline
        \rowcolor{gray!30}
        \textbf{AppiaDet (Ours)} & RGB & \textbf{92.84} & 91.02 & \textbf{91.92} & \textbf{85.05} & \textbf{3.9} \\
        \bottomrule
    \end{tabular}
\end{table}

For multi-class semantic segmentation on Agricultural Off-Road, AppiaDet achieves an mIoU of 71.32\%, an mAcc of 79.13\%, and an mFscore of 81.15\%, as shown in Table~\ref{tab.aod}. AppiaDet outperforms DFormer on all three metrics and achieves a higher mIoU than the single-source SegFormer. These results further demonstrate the effectiveness of AppiaDet for multi-class semantic segmentation in challenging agricultural environments.

The qualitative results on the Agricultural Off-Road dataset are presented in Fig.~\ref{fig.aod_quality}. Compared with existing methods, AppiaDet achieves more accurate semantic segmentation in complex agricultural environments, further demonstrating the effectiveness of incorporating geometric features into contextual features for unstructured scene understanding.

\begin{figure*}[!t]
    \centering
    \includegraphics[width=0.99\textwidth]{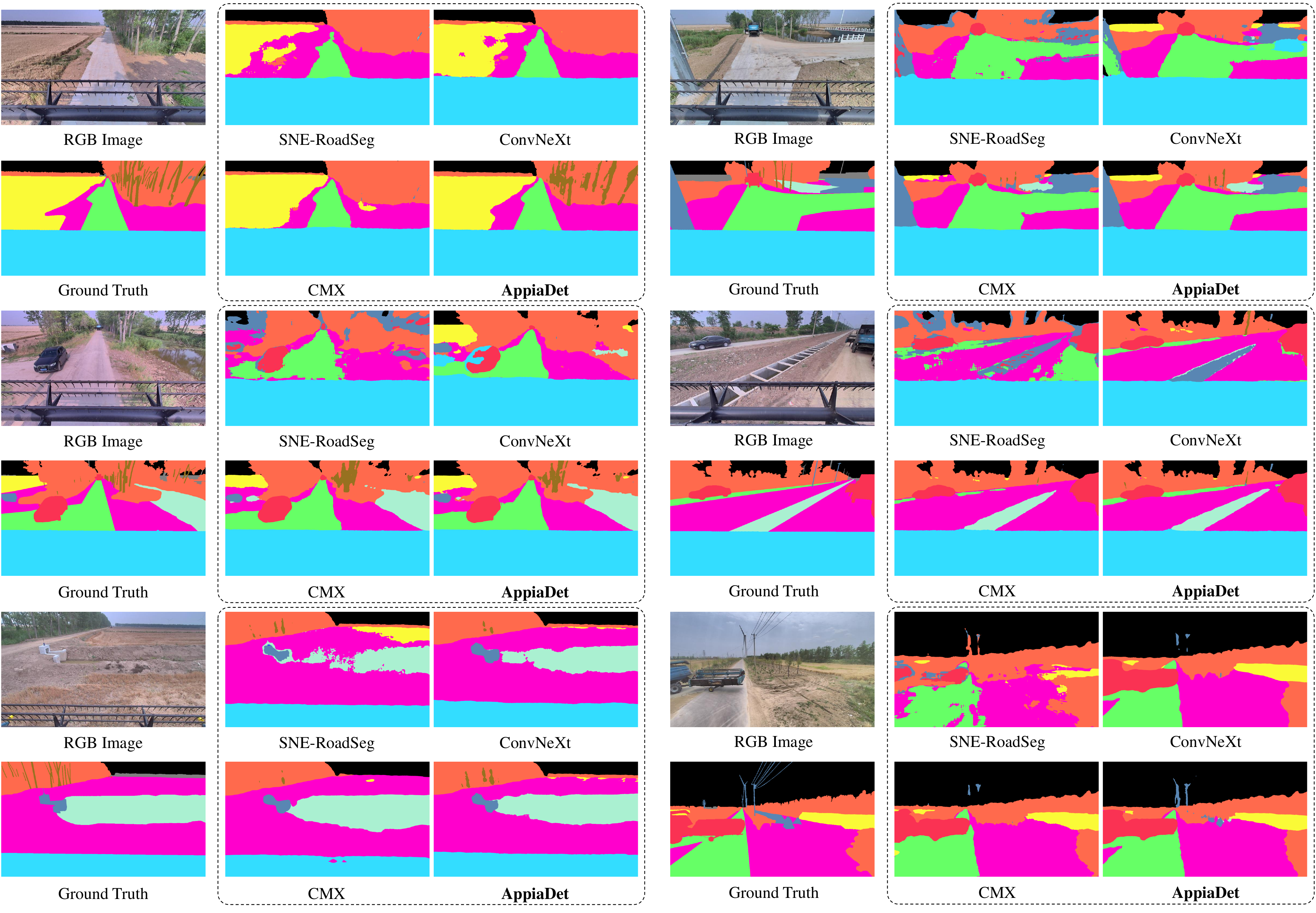}
    \caption{Qualitative comparisons among SoTA semantic segmentation networks on the Agricultural Off-Road dataset.}
    \label{fig.aod_quality}
\end{figure*}

}

\begin{table}[t]
    \settablefont
    \centering
    \caption{
        Quantitative comparisons among networks for semantic segmentation on the Agricultural Off-Road Dataset.
    }
    \label{tab.aod}
    \setlength{\tabcolsep}{0.5em}
    \begin{tabular}{l|c | c c c c}
        \toprule
        Networks & Input & mIoU (\%) $\uparrow$ & mAcc (\%) $\uparrow$ & mFsc (\%) $\uparrow$ & mPre (\%) $\uparrow$ \\
        \hline
        \hline
        DeepLabv3+ & RGB & 37.70 & 48.86 & 50.13 & 52.09 \\
        SegFormer & RGB & 64.24 & 74.01 & 74.56 & 75.41 \\
        ConvNeXt & RGB & 49.84 & 58.85 & 59.11 & 70.98 \\
        MaskFormer & RGB & 62.94 & 72.77 & 73.32 & 74.30 \\
        \hline
        FuseNet & RGB-D & 22.51 & 27.80 & 30.28 & 66.03 \\
        MFNet & RGB-D & 27.84 & 34.28 & 37.65 & 58.82 \\
        SNE-RoadSeg & RGB-N & 39.62 & 49.74 & 51.40 & 53.52 \\
        CMX & RGB-D & 68.91 & 77.05 & 79.44 & 82.99 \\
        DFormer & RGB-D & 70.25 & 77.72 & 80.30 & \textbf{85.11} \\
        RoadFormer+ & RGB-N & 66.03 & 73.04 & 76.65 & 84.50 \\
        \hline
        \rowcolor{gray!30}
        \textbf{AppiaDet (Ours)} & RGB & \textbf{71.32} & \textbf{79.13} & \textbf{81.15} & 84.75 \\
        \bottomrule
    \end{tabular}
\end{table}

\subsubsection{Zero-Shot Generalization}
We further evaluate zero-shot generalization through two settings. First, we train the models on Appia-DAD and directly evaluate them on KITTI Road. As shown in Table~\ref{tab.generalizability}, AppiaDet achieves an IoU of 75.82\%, outperforming SoTA methods CMX and RoadFormer+.

\begin{table}[t!]
        \settablefont
	\centering
	\caption{
    Generalization performance of models trained on the Appia-DAD dataset and tested on the KITTI Road dataset. 
	}
\label{tab.generalizability}
	\setlength{\tabcolsep}{1.5mm}
	\begin{tabular}
	    {l|c c c c c}
		\toprule
		  {Networks} & IoU (\%) $\uparrow$ & Fsc (\%) $\uparrow$ & Acc (\%) $\uparrow$ & Pre (\%) $\uparrow$ & Rec (\%) $\uparrow$ \\
		\hline
            \hline
            ConvNeXt \cite{liu2022convnext} & 67.27 & 80.43 & \textbf{94.45}  &    67.6   & \textbf{99.28}  \\
            CMX \cite{zhang2023cmx} & 73.84 & 84.95 & 91.98  &    80.1   & 90.42 \\
            RoadFormer+ \cite{huang2024roadformer+} & 68.46 & 81.28 & 93.75  &   70.26   &  96.4 \\
            \hline
		\rowcolor{gray!30}
		\textbf{AppiaDet (Ours)} &\textbf{75.82} &\textbf{86.24} & 91.28  &\textbf{85.84}   & 86.65 \\
        
    	\bottomrule
		\end{tabular}
\end{table}

\clb{
Second, we train the models on nuScenes and directly evaluate them on Cityscapes without additional fine-tuning. The results are presented in Table~\ref{tab.cityscapes_generalization}. AppiaDet achieves an IoU of 92.28\% and an F1-score of 95.99\%, while DFormer, RoadFormer+, and CMX achieve IoU scores of 90.38\%, 90.03\%, and 87.76\%, respectively. These evaluations provide further evidence that the learned geometric features remain effective when transferred to previously unseen driving environments.

}

\begin{table}[t]
    \settablefont
    \centering
    \caption{
        Generalization performance of drivable area detection models trained on the nuScenes dataset and tested on the Cityscapes dataset.
    }
    \label{tab.cityscapes_generalization}
    \setlength{\tabcolsep}{0.8em}
    \begin{tabular}{l|c | c c c c}
        \toprule
        Networks & Input & IoU (\%) $\uparrow$ & Fsc (\%) $\uparrow$ & Pre (\%) $\uparrow$ & Rec (\%) $\uparrow$ \\
        \hline
        \hline
        DeepLabv3+ & RGB & 77.92 & 87.59 & 79.50 & 97.51 \\
        SegFormer & RGB & 84.14 & 91.39 & 86.74 & 96.56 \\
        ConvNeXt & RGB & 83.81 & 91.19 & 86.20 & 96.80 \\
        MaskFormer & RGB & 86.27 & 92.63 & 89.19 & 96.35 \\
        \hline
        RTFNet & RGB-D & 62.03 & 76.57 & 62.87 & 97.90 \\
        FuseNet & RGB-D & 67.07 & 80.29 & 67.72 & \textbf{98.58} \\
        MFNet & RGB-D & 76.00 & 86.37 & 77.70 & 97.21 \\
        SNE-RoadSeg & RGB-N & 82.05 & 90.14 & 84.64 & 96.41 \\
        CMX & RGB-D & 87.76 & 93.48 & 90.89 & 96.22 \\
        DFormer & RGB-D & 90.38 & 94.95 & 92.69 & 97.32 \\
        RoadFormer+ & RGB-N & 90.03 & 94.75 & 95.32 & 94.19 \\
        \hline
        \rowcolor{gray!30}
        \textbf{AppiaDet (Ours)} & RGB & \textbf{92.28} & \textbf{95.99} & \textbf{95.59} & 96.38 \\
        \bottomrule
    \end{tabular}
\end{table}

\begin{figure}
	\centering
	\includegraphics[width=0.49\textwidth]{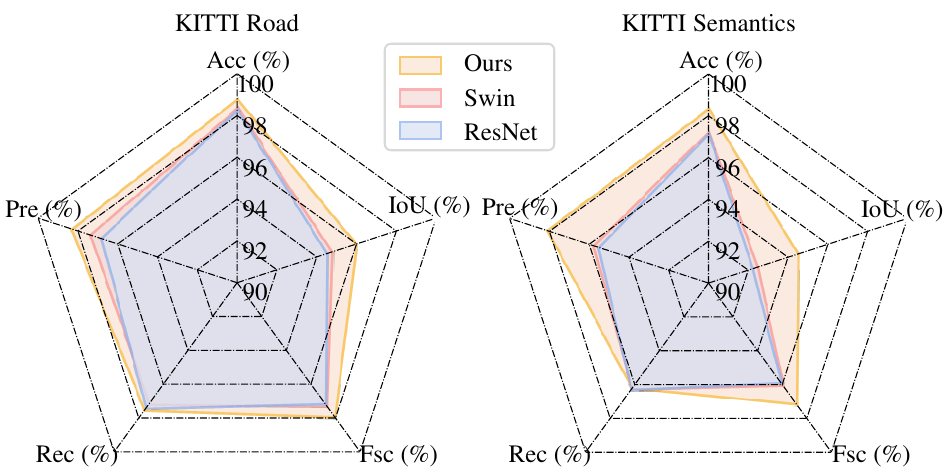}
    \vspace{-1.5em}
	\caption{Ablation study on encoder selection.}
	\label{fig.encoder_ablation}
\end{figure}

\subsection{Ablation Studies}
\label{sect.ablation}

We first perform an ablation study to evaluate different encoder architectures, including ResNet \cite{he2016resnet} and Swin Transformer \cite{liu2021swin}. As illustrated in Fig. \ref{fig.encoder_ablation}, our AppiaDet encoder outperforms both alternative encoders, achieving higher F1-scores and IoU on the KITTI Road and KITTI Semantics datasets.

\clb{
Moreover, we conduct further ablation studies to evaluate the effectiveness of the multi-scale deep supervision strategy and the proposed geometric feature transformation and infusion strategy.
As shown in Table~\ref{tab.GFTI_ablation}, incorporating the multi-scale deep supervision strategy significantly improves the segmentation performance. To isolate the effect of auxiliary self-supervised depth training, we further introduce the D-Loss configuration, in which the depth objective is retained while no depth decoder features are passed to the segmentation branch. Therefore, the performance difference between the DS and D-Loss configurations directly reflects the contribution of auxiliary depth training through the weight-sharing encoder.

We then progressively introduce geometric features into the segmentation branch. Directly utilizing the depth decoder features further improves the performance, while applying GFT to transform these features into surface normal features provides an additional gain by implicitly capturing planar characteristics. 
The improvement brought by GFT is more pronounced on nuScenes multi-class semantic segmentation than on KITTI Semantics, suggesting that the transformed surface normal features are particularly beneficial for scene understanding tasks that require more detailed geometric discrimination.
In both the D-Feat and GFT configurations, which do not incorporate GFI, geometric features and contextual features are combined through simple element-wise addition. This allows us to better isolate the additional performance gains attributable to GFI.
Finally, incorporating GFI further improves the results, and the full AppiaDet achieves the best performance. These results clearly separate the benefit of auxiliary depth training from the additional gains brought by geometric feature transformation and infusion, thereby demonstrating the effectiveness of the proposed GFTI design.}
\clb{We further conduct a three-seed run-to-run stability analysis on KITTI Semantics, which shows consistent performance improvements from GFT and GFI across independent training runs. The detailed results are provided in the supplementary materials.}

\begin{table}[!t]
\settablefont
\centering
\caption{Ablation study on the multi-scale deep supervision strategy and the geometric feature transformation and infusion strategy. Performance on KITTI Semantic and nuScenes is evaluated using IoU and mIoU, respectively.
``Baseline'' denotes the basic AppiaDet backbone with standard segmentation supervision;
``DS'' denotes the proposed multi-scale deep supervision strategy;
``D-Loss'' denotes auxiliary self-supervised depth training;
``D-Feat'' denotes passing depth decoder features to the segmentation branch;
``GFT'' denotes geometric feature transformation;
``GFI'' denotes geometric feature infusion.}
\label{tab.GFTI_ablation}
\setlength{\tabcolsep}{5.0pt}
\begin{tabular}{l|c|cc|cc|c|c}
\toprule
\multirow{2}{*}{Configurations}
& \multirow{2}{*}{DS}
& \multicolumn{2}{c|}{Depth}
& \multicolumn{2}{c|}{GFTI}
& \multirow{2}{*}{KITTI}
& \multirow{2}{*}{nuScenes} \\
\cline{3-6}
& & D-Loss & D-Feat & GFT & GFI & & \\
\hline
\hline
Baseline
&  &  &  &  &  & 92.21 & 68.17 \\

+ DS
& \checkmark &  &  &  &  & 93.47 & 69.98 \\

+ D-Loss
& \checkmark & \checkmark &  &  &  & 93.59 & 71.21 \\

+ D-Feat
& \checkmark & \checkmark & \checkmark &  &  & 93.73 & 73.14 \\

+ GFT
& \checkmark & \checkmark & \checkmark & \checkmark &  & 94.20 & 75.92 \\

\hline
\rowcolor{gray!30}
\textbf{Full AppiaDet}
& \checkmark
& \checkmark
& \checkmark
& \checkmark
& \checkmark
& \textbf{94.49}
& \textbf{76.73} \\

\bottomrule
\end{tabular}
\end{table}

\subsection{Computational Efficiency and Practical Applicability}
\label{sect.real_time}

\subsubsection{Comparisons of Computational Efficiency}
\begin{figure}[!t]
	\centering
	\includegraphics[width=0.49\textwidth]{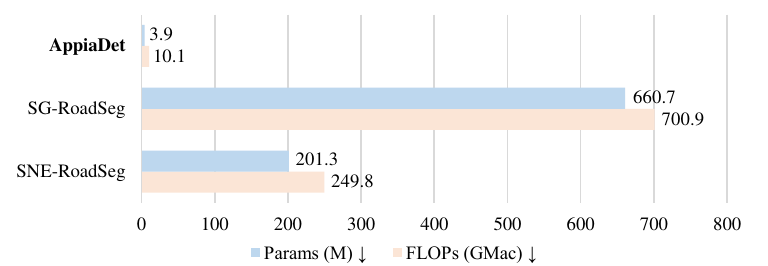}
    \vspace{-1.5em}
	\caption{Comparisons of learnable parameters and FLOPs among AppiaDet, SG-RoadSeg, and SNE-RoadSeg.}
	\label{fig.flops}
\end{figure}

Fig.~\ref{fig.flops} compares the original learnable parameters and FLOPs of AppiaDet, SNE-RoadSeg, and SG-RoadSeg, providing a model-complexity comparison.
{AppiaDet is approximately 52 times and 169 times more lightweight than SNE-RoadSeg and SG-RoadSeg, respectively. Additionally, its FLOPs are reduced by approximately 25 and 69 times compared to SNE-RoadSeg and SG-RoadSeg, respectively. Surprisingly, this significant reduction in model size does not compromise the F1-score or IoU, which further demonstrates the advancements in AppiaDet's design.}

\clb{
We further measure inference latency and segmentation accuracy on the same hardware platforms to examine whether the reduced computational complexity translates into practical runtime advantages. 
To examine the computational efficiency of AppiaDet, we first compare the original network implementations on an NVIDIA RTX 4060 Laptop GPU paired with an Intel i7-12650H CPU @ 2.30 GHz. All methods are evaluated at the same input resolution of 640 $\times$ 192 with a batch size of 4 and without TensorRT or pruning optimization. As shown in Table~\ref{tab.runtime_rtx}, AppiaDet achieves an average inference latency of 6.99 ms per image, compared with 42.36 ms for CMX and 21.85 ms for DFormer, while achieving a higher IoU on Appia-DAD. These results further demonstrate the favorable trade-off between efficiency and accuracy of our proposed AppiaDet.

\begin{table}[t]
    \settablefont
    \centering
    \caption{
        Runtime comparisons on the same hardware platform (NVIDIA RTX 4060 Laptop GPU). All methods are evaluated at a resolution of 640 $\times$ 192 with a batch size of 4 under the same inference setting, without TensorRT/pruning optimization. The latency is reported per image.
    }
    \label{tab.runtime_rtx}
    \setlength{\tabcolsep}{0.5em}
    \begin{tabular}{l|c | c c c c}
        \toprule
        Methods & Input & Params (M) $\downarrow$ & IoU (\%) $\uparrow$ & Fsc (\%) $\uparrow$ & Latency (ms) $\downarrow$ \\
        \hline
        \hline
        DeepLabv3+~\cite{chen2018deeplabv3+} & RGB & 41.22 & 58.07 & 73.48 & 68.01 \\
        ConvNeXt~\cite{liu2022convnext} & RGB & 120.81 & 70.09 & 82.41 & 35.68 \\
        \hline
        CMX~\cite{zhang2023cmx} & RGB-D & 138.81 & 80.09 & 88.94 & 42.36 \\
        DFormer~\cite{yin2023dformer} & RGB-D & 39.02 & 71.98 & 83.71 & 21.85 \\
        \hline
        \rowcolor{gray!30}
        \textbf{AppiaDet (Ours)} & RGB & \textbf{3.88} & \textbf{81.91} & \textbf{90.06} & \textbf{6.99} \\
        \bottomrule
    \end{tabular}
\end{table}

\subsubsection{Practical Applicability and Embedded Deployment}

Moreover, we optimize the network using pruning techniques and TensorRT, and deploy it on the NVIDIA Jetson AGX Orin embedded system to validate its practical applicability. This deployment enables real-time inference and serves as an experimental verification of AppiaDet's efficiency and effectiveness in real-world scenarios. The network achieves a processing speed of $\sim$94 frames per second (FPS) for images with a resolution of 640 $\times$ 192 pixels on the Appia-DAD dataset and $\sim$77 FPS for images with a resolution of 512 $\times$ 288 pixels on the nuScenes dataset.

While the preceding RTX 4060 evaluation compares AppiaDet with different SoTA methods, we further conduct a \clb{additional} comparison on this embedded platform to investigate the effectiveness of our geometric feature utilization strategy under limited computational resources. To isolate the architectural differences, all three configurations employ the same AppiaDet RGB encoder architecture, segmentation decoder, and multi-scale deep supervision strategy during post-pruning fine-tuning. Specifically, the RGB-only baseline utilizes contextual features alone, while the two-encoder baseline employs an additional encoder to extract geometric features from depth maps derived from LiDAR, generated through projection and nearest-neighbor interpolation on nuScenes. In contrast, AppiaDet directly transforms {depth decoder features into surface normal features} through GFT and subsequently infuses them into contextual features through GFI, avoiding an additional geometric encoder.

As shown in Table~\ref{tab.runtime_jetson}, AppiaDet achieves 76.73\% mIoU with only 3.9 million parameters and 10.08 GFLOPs, compared with 70.35\% mIoU, 6.7 million parameters, and 14.42 GFLOPs for the two-encoder baseline. Compared with the RGB-only baseline, AppiaDet improves mIoU from 68.17\% to 76.73\% with only 0.3 million additional parameters. After deployment optimization, AppiaDet maintains 76.24\% mIoU at 77.3 FPS, achieving approximately 1.58 times the inference rate of the two-encoder baseline while approaching the 79.4 FPS of the RGB-only baseline. These results demonstrate the favorable trade-off between efficiency and accuracy of the proposed GFTI strategy on resource-constrained embedded hardware. 

For deployment, the trained PyTorch model is exported to ONNX and converted to TensorRT with FP32 precision, without FP16 or INT8 quantization. The evaluation is performed with a batch size of 4 and a {20-iteration warm-up}. The inference time per batch is normalized by the batch size to obtain the average inference time per image, which is then converted to FPS. For pruning, we remove redundant dense connections between feature extraction modules at the same resolution in the segmentation decoder, while preserving the main data flow, cross-scale upsampling paths, and final prediction structure. The pruned model is subsequently fine-tuned to recover segmentation performance. An illustration and additional details of the segmentation decoder pruning strategy are provided in the supplementary materials.

}

\begin{table}[t]
    \settablefont
    \centering
    \caption{
        Comparison of segmentation accuracy and inference efficiency on the NVIDIA Jetson AGX Orin embedded platform under matched network configurations. All configurations employ the same RGB encoder architecture, segmentation decoder, and multi-scale deep supervision strategy during post-pruning fine-tuning. Input images from nuScenes are resized to 512 $\times$ 288 pixels. The ``mIoU (D)'' denotes the segmentation mIoU after deployment optimization, while FPS is measured using the corresponding deployed models.
    }
    \label{tab.runtime_jetson}
    \setlength{\tabcolsep}{0.2em}
    \begin{tabular}{l|c c c c c}
        \toprule
        Method & Params (M) $\downarrow$ & FLOPs (G) $\downarrow$ & mIoU (\%) $\uparrow$ & mIoU (D) (\%) $\uparrow$ & FPS $\uparrow$ \\
        \hline
        \hline
        RGB-only baseline & \textbf{3.6} & \textbf{9.65} & 68.17 & 67.52 & \textbf{79.4} \\
        Two-encoder baseline & 6.7 & 14.42 & 70.35 & 69.76 & 48.8 \\
        \hline
        \rowcolor{gray!30}
        \textbf{AppiaDet (Ours)} & 3.9 & 10.08 & \textbf{76.73} & \textbf{76.24} & 77.3 \\
        \bottomrule
    \end{tabular}
\end{table}

\begin{figure*}[!t]
	\centering
	\includegraphics[width=0.99\textwidth]{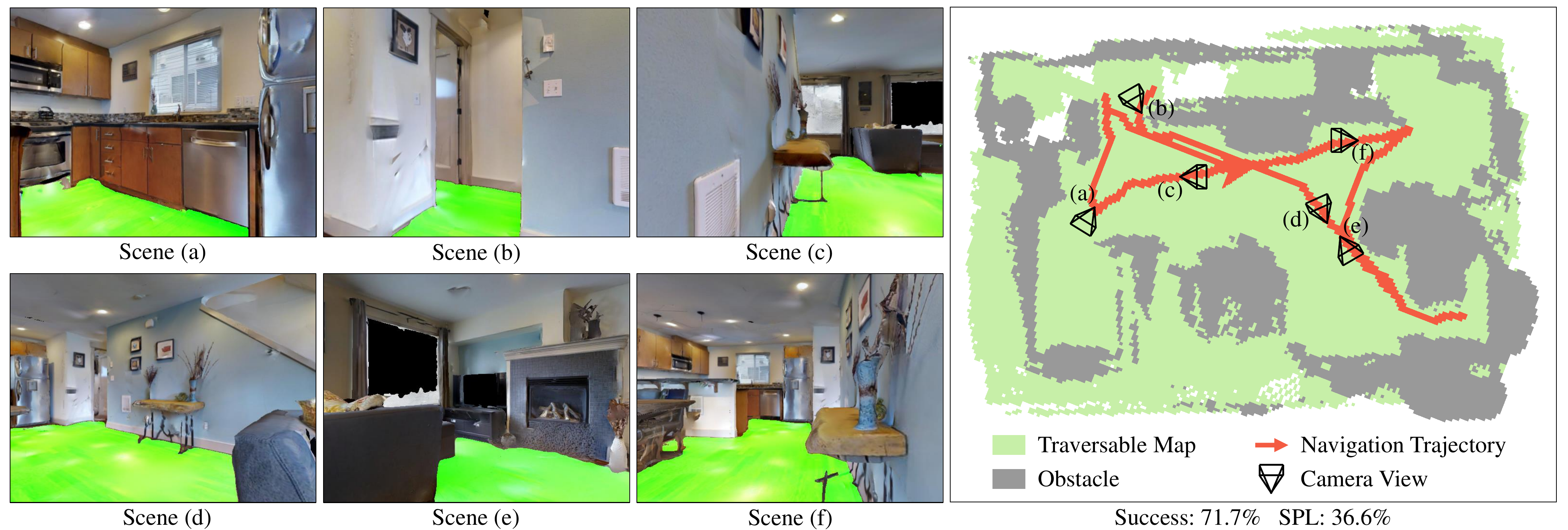}
	\caption{Application of AppiaDet for the object-goal navigation task.}
	\label{fig.nav}
\end{figure*}

\begin{table}[t]
    \settablefont
    \centering
    \caption{
        Object-goal navigation comparison with different perception modules under the same robotic setup.
    }
    \label{tab.navigation}
    \setlength{\tabcolsep}{1.5em}
    \begin{tabular}{l|c | c c}
        \toprule
        Perception Module & Input & Success Rate (\%) $\uparrow$ & SPL (\%) $\uparrow$ \\
        \hline
        \hline
        SegFormer & RGB & 31.2 & 10.7 \\
        RoadFormer+ & RGB-N & 68.3 & 34.2 \\
        \hline
        \rowcolor{gray!30}
        \textbf{AppiaDet (Ours)} & RGB & \textbf{71.7} & \textbf{36.6} \\
        \bottomrule
    \end{tabular}
\end{table}

\subsection{Application to Downstream Navigation}
We further incorporate AppiaDet into an object-goal navigation (OGN) framework based on the study~\cite{OGN} using the Gibson dataset~\cite{xia2018gibson}, to examine its applicability in downstream navigation. \clb{To isolate the contribution of the perception module, we compare AppiaDet with SegFormer and RoadFormer+ while keeping the remaining navigation pipeline unchanged. As shown in Table~\ref{tab.navigation}, the OGN framework equipped with AppiaDet achieves a success rate (SR) of 71.7\% and a success weighted by path length (SPL) of 36.6\%, compared with 68.3\% and 34.2\% for RoadFormer+, and 31.2\% and 10.7\% for SegFormer. The improved navigation results demonstrate that the geometric and contextual features learned by AppiaDet contribute to downstream perception without modifying the planning and control framework. The corresponding navigation examples are presented in Fig.~\ref{fig.nav}.}

\subsection{Potential Failure Case Analysis}
\begin{figure}
	\centering
	\includegraphics[width=0.49\textwidth]{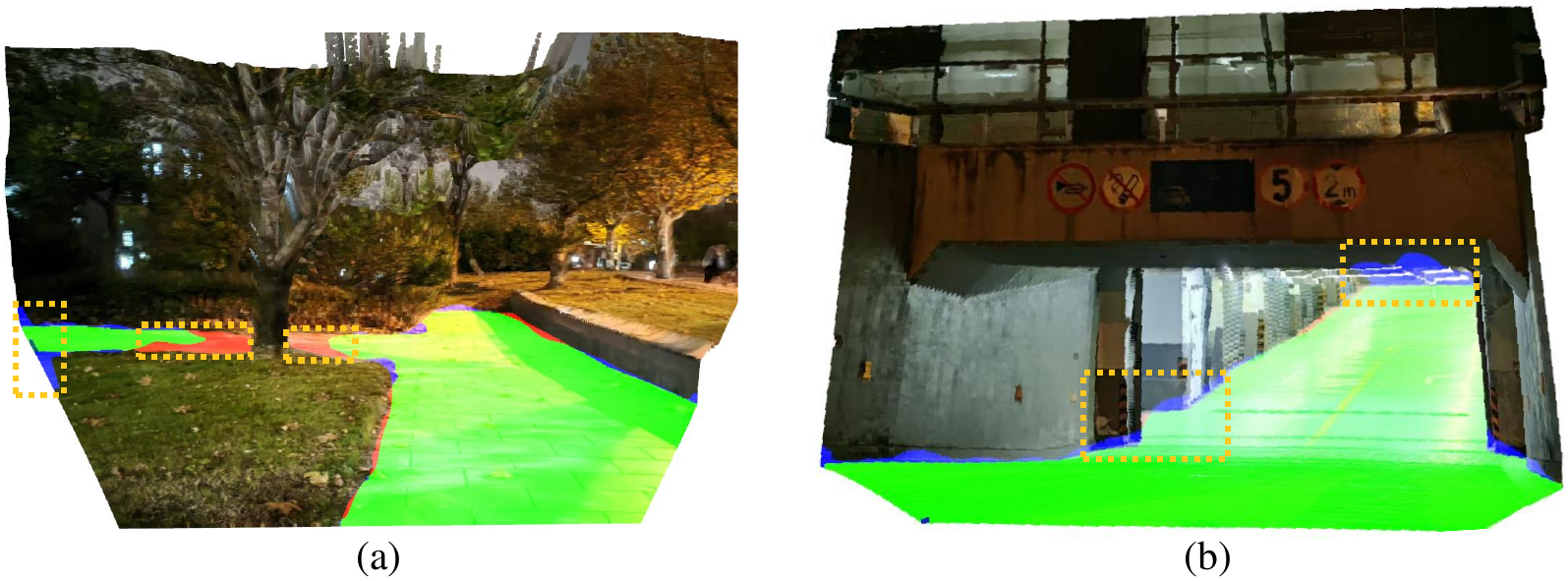}
     \vspace{-1.5em}
	\caption{Unsatisfactory results on the Appia-DAD dataset. The results are visualized with true-positive classifications in green, false-positive in blue, and false-negative in red.}
	\label{fig.error}
\end{figure}

As shown in Fig.~\ref{fig.error}(a), AppiaDet struggles to accurately detect narrow roads at night, especially in discontinuous regions where the road is visually occluded by a tree. Additionally, as illustrated in Fig. \ref{fig.error}(b), varying illumination conditions in underground parking entrances can also lead to misclassification of drivable areas. 
\clb{
These examples also highlight a limitation of the proposed geometric feature utilization strategy. Although GFT introduces complementary surface normal features derived from monocular depth representations, such geometric cues may become less reliable when scene structures are difficult to infer from RGB images due to severe occlusions or abrupt illumination changes. Consequently, the additional geometric information cannot fully resolve the visual ambiguities encountered under these challenging conditions.
}
Despite its suboptimal performance in these challenging cases, AppiaDet still demonstrates a clear advantage over existing methods, as analyzed in Sect.~\ref{sec.comparison_with_sota}.

\section{Conclusion and Future Work}
\label{sec.conclusion}

This article introduced AppiaDet, a single-source drivable area detection network that is robust, highly efficient, and deployable. \clb{We proposed a mathematically interpretable geometric feature transformation and infusion (GFTI) strategy, which directly transforms depth decoder features into surface normal features and incorporates them into contextual features without requiring additional range sensors or a separate geometric encoder. To demonstrate the effectiveness and robustness of AppiaDet under diverse environmental conditions, we conducted extensive experiments on KITTI, Appia-DAD, nuScenes, ORFD, and Agricultural Off-Road datasets, covering both drivable area detection and multi-class semantic segmentation. Furthermore, we performed zero-shot generalization evaluation on KITTI and Cityscapes datasets, demonstrating the generalization capability of AppiaDet in previously unseen driving environments. Additional runtime comparisons and experiments on the NVIDIA Jetson AGX Orin platform further demonstrated the computational efficiency and practical applicability of our algorithm. To further improve performance in highly dynamic environments, our future work will focus on incorporating event-based in-sensor computing hardware when deploying the algorithm to downstream robotic systems, enabling holistic system-level optimization.
}

\normalem
\section*{Acknowledgment}

This work was supported in part by the National Natural Science Foundation of China under Grant 62473288, and Grant 62233013, in part by the Explorers Program of Shanghai (Basic Research Funding) under Grant 26TS1404200, in part by the Fok Ying Tung Education Foundation under Grant 2026094, in part by the Fundamental Research Funds for the Central Universities, in part by NIO University Programme (NIO UP), and in part by the Xiaomi Young Talents Program.

The authors would like to thank Dr. Wenbin Tian and Qi Zhang from China Agricultural University for providing the image datasets of unstructured farmland environments. These datasets are publicly available on GitHub at \url{https://github.com/CAU457/agriculture_offroad_dataset.git}.

\bibliographystyle{IEEEtran}
\bibliography{ref}

\end{document}